\documentclass{article}

\makeatletter
\def\input@path{{styles/}}
\makeatother
\usepackage[preprint]{colm2026_conference}
\usepackage{fontspec}

\normalfont
\usepackage{microtype}
\usepackage{graphicx}
\graphicspath{{./}{fig/}}
\usepackage{trimclip}
\usepackage{xcolor}
\usepackage{booktabs}
\usepackage{array}
\usepackage{colortbl}
\usepackage{float}
\usepackage{enumitem,titletoc}
\usepackage{wrapfig}
\usepackage{subcaption}
\usepackage{tikz}
\usepackage{tcolorbox}
\usepackage{pgfplots}

\usepackage{fontawesome5}
\newcommand{\emailicon}{\textsuperscript{\faEnvelope[regular]}}

\pgfplotsset{compat=1.18}
\usepgfplotslibrary{groupplots}

\usepackage{amsmath,amssymb,amsfonts}
\usepackage{booktabs}
\usepackage{multirow}
\usepackage{colortbl}
\usepackage{graphicx}
\usepackage{xcolor}
\usepackage{xspace}
\usepackage{pifont}
\usepackage{tikz}
\usetikzlibrary{arrows.meta,positioning,fit,calc}

\definecolor{abyss}{HTML}{121D36}
\definecolor{polarnight}{HTML}{1A2947}
\definecolor{nebula}{HTML}{2B3F66}
\definecolor{electricblue}{HTML}{3866FF}
\definecolor{covercream}{HTML}{EEF3FA}
\definecolor{rossGroupTint}{HTML}{EAF2F8}
\definecolor{rossRowTint}{HTML}{EEF3FA}
\definecolor{rossDeltaGain}{HTML}{1D4ED8}
\definecolor{rossDeltaLoss}{HTML}{B91C1C}
\definecolor{rossAmber}{HTML}{C87D20}
\definecolor{baselinegray}{HTML}{F0F0F0}

\newcommand{\cmark}{\textcolor{rossDeltaGain}{\ding{51}}}
\newcommand{\xmark}{\textcolor{rossDeltaLoss}{\ding{55}}}
\newcommand{\gain}[1]{\textcolor{rossDeltaGain}{\textbf{#1}}}
\newcommand{\loss}[1]{\textcolor{rossDeltaLoss}{\textbf{#1}}}

\def\ispevekreport{1}

\setlist[itemize]{leftmargin=*,topsep=2pt,itemsep=1pt}
\setlist[enumerate]{leftmargin=*,topsep=2pt,itemsep=1pt}

\makeatletter
\newenvironment{suppFigure}{%
  \par\noindent\begin{minipage}{\linewidth}%
  \def\@captype{figure}\captionsetup{hypcap=false}\centering
}{\end{minipage}\par\medskip}
\makeatother

\usepackage[hypertexnames=false]{hyperref}
\usepackage{url}
\usepackage[capitalize,noabbrev]{cleveref}
\crefname{section}{Sec.}{Secs.}
\Crefname{section}{Sec.}{Secs.}
\crefname{table}{Tab.}{Tabs.}
\crefname{figure}{Fig.}{Figs.}

\makeatletter
\DeclareRobustCommand\onedot{\futurelet\@let@token\@onedot}
\def\@onedot{\ifx\@let@token.\else.\null\fi\xspace}
 
\def\ie{\emph{i.e}\onedot}

\makeatother

\newcommand{\maketitlesupplementary}{%
  \startcontents[appendix]%
  \appendix
  \setcounter{page}{1}%
  \renewcommand{\theHsection}{supp.\Alph{section}}%
  \renewcommand{\theHsubsection}{supp.\Alph{section}.\arabic{subsection}}%
  \begin{center}
    \Large\textbf{\reporttitle}\\[0.5em]
    Supplementary Material
  \end{center}
  \vspace{0.5em}%
  \begin{center}
    \large\bfseries Contents
  \end{center}
  \printcontents[appendix]{}{1}{\setcounter{tocdepth}{2}}%
  \clearpage
}

\definecolor{abyss}{HTML}{121D36}
\definecolor{polarnight}{HTML}{1A2947}
\definecolor{nebula}{HTML}{2B3F66}
\definecolor{steeltrail}{HTML}{6D87BD}
\definecolor{skytrail}{HTML}{8FA8D8}
\definecolor{starlight}{HTML}{DFE7F5}
\definecolor{warmstar}{HTML}{E8D9C4}
\definecolor{electricblue}{HTML}{3866FF}
\definecolor{covercream}{HTML}{EEF3FA}
\definecolor{coveraccent}{HTML}{3866FF}
\colorlet{pevekpurple}{skytrail}
\colorlet{bargray}{steeltrail}
\colorlet{barlgray}{starlight}

\newfontfamily\outfit[
  Path=assets/fonts/,
  UprightFont=Outfit-Regular.ttf,
  BoldFont=Outfit-SemiBold.ttf
]{Outfit}

\newcommand{\reportauthors}{AllSpark Research $\cdot$ Pevek Multimodal Foundation Team}
\newcommand{\reportshort}{Homework in the Wild}
\newcommand{\reportsubtitle}{Revealing the Perception-Reasoning Imbalance in Multimodal Foundation Models}
\newcommand{\reporttitle}{\reportshort: \reportsubtitle}

\hypersetup{
  pdftitle={Homework in the Wild: Revealing the Perception-Reasoning Imbalance in Multimodal Foundation Models},
  pdfauthor={AllSpark Research, Pevek Multimodal Foundation Team},
  colorlinks=true,
  linkcolor=electricblue,
  citecolor=electricblue,
  urlcolor=coveraccent,
  filecolor=electricblue
}
\setcitestyle{numbers,square,comma,sort&compress}

\title{\reporttitle}
\author{\reportauthors}

\makeatletter
\providecommand\@LN@col[1]{}
\providecommand\@LN[2]{}
\makeatother

\begin{document}
\raggedbottom

\fancyhead{}
\renewcommand{\headrulewidth}{0pt}
\color{abyss}
\thispagestyle{empty}

\vspace*{-0.44in}
\begin{tcolorbox}[
  width=\linewidth,
  colback=covercream,
  colframe=covercream,
  boxrule=0pt,
  arc=14pt,
  outer arc=14pt,
  boxsep=0pt,
  left=20pt,
  right=20pt,
  top=13pt,
  bottom=11pt
]
  {\outfit\fontsize{21.5}{25.5}\selectfont\bfseries\centering
    \textcolor{coveraccent}{\reportshort}:\hspace{0.25em}\reportsubtitle\par}
  \vspace{1.45em}
  {\bfseries\centering AllSpark Team\par}

  \vspace{0.75em}
  \begingroup
  \normalfont
  \setlength{\parindent}{0pt}
  \setlength{\parskip}{0pt}
  Recent multimodal large language models (MLLMs) can solve Olympiad-level reasoning problems from clean images yet struggle to read basic symbols and spatial relations in human-legible photographs. We term this mismatch between advanced reasoning and fragile visual perception the \textbf{Perception--Reasoning Imbalance}.
To investigate this imbalance, we introduce Homework in the Wild (\textsc{HIW-100}), a benchmark comprising $100$ homework problem groups that pair naturally captured student photographs with corresponding digital versions.
Across $15$ frontier MLLMs, accuracy drops by $21.0\text{--}60.0$ percentage points on photographs, with a mean drop of $33.9$ points.
Extended reasoning, using token budgets up to $96\mathrm{K}$ or provider-specific maximum reasoning settings, does not close this gap: the best observed wild-image accuracy is $69.0\%$, and some models regress by up to $13.0$ points.
Error analysis identifies perceptual errors in $87.8\%$ of $288$ audited clean-correct/wild-incorrect responses, involving glyph recognition, spatial relation binding, and separation of printed content from student annotations.
Attention analysis, together with image rotation correction and handwriting removal, provides further evidence for these perceptual failures.
Motivated by these findings, we develop a self-alignment method that trains a model on its own verified clean-image solutions paired with synthetically degraded views. This approach improves wild accuracy by $7.0\text{--}9.0$ points and reduces the clean--wild gap by $23.7\%\text{--}31.6\%$, alongside a $2\text{--}3$-point decline in clean-image accuracy.
Together, our benchmark, diagnostic analyses, and self-alignment method provide a systematic approach to identifying and reducing perceptual failures in real-world multimodal reasoning.

  \par
  \endgroup

  \vspace{0.65em}
  \noindent
  \begin{minipage}[b]{0.72\linewidth}
    \outfit\fontsize{8.4}{10.2}\selectfont
    \textbf{Date:} \today\\[-0.1em]
    \textbf{Code:} \href{https://github.com/AllSpark-Research/HIW-100}{https://github.com/AllSpark-Research/HIW-100}\\[-0.1em]
    \textbf{Dataset:} \href{https://huggingface.co/datasets/AllSpark-Research/HIW-100}{https://huggingface.co/datasets/AllSpark-Research/HIW-100}
  \end{minipage}%
  \hfill
  \begin{minipage}[b]{0.25\linewidth}
    \raggedleft
    \raisebox{-0.30em}{\includegraphics[height=16pt]{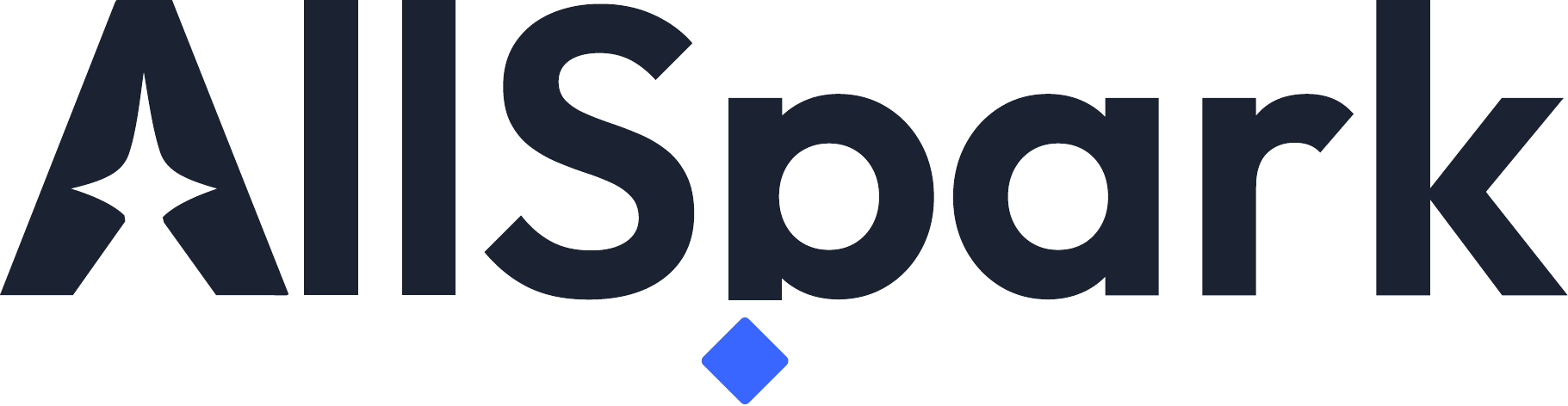}}%
  \end{minipage}
\end{tcolorbox}

\vspace{0.1em}
\newsavebox{\coverplot}
\sbox{\coverplot}{\includegraphics[width=\linewidth]{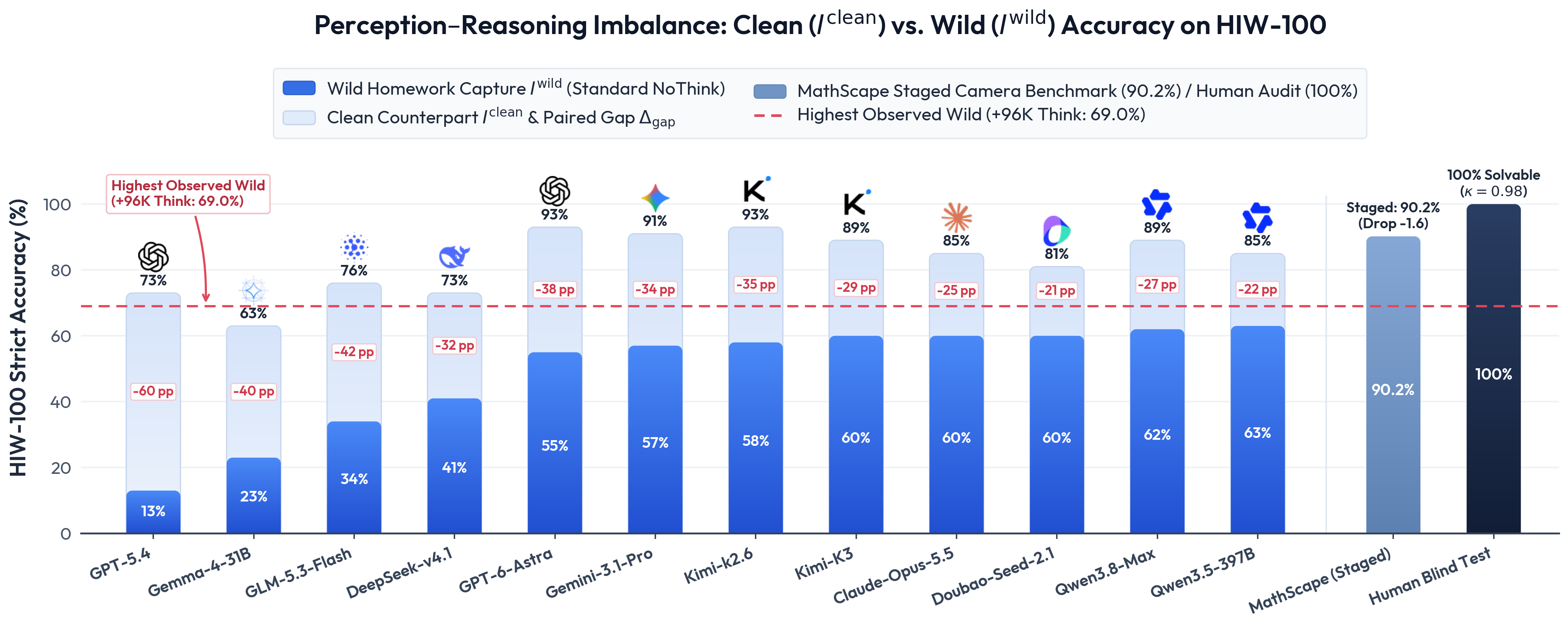}}
\newlength{\coverplotheight}
\setlength{\coverplotheight}{\dimexpr\pagegoal-\pagetotal-2\intextsep-4\baselineskip-4pt\relax}
\ifdim\coverplotheight>0pt
  \ifdim\coverplotheight<\dimexpr\ht\coverplot+\dp\coverplot\relax
    \sbox{\coverplot}{\resizebox*{!}{\coverplotheight}{\usebox{\coverplot}}}
  \fi
\fi
\begin{figure}[H]
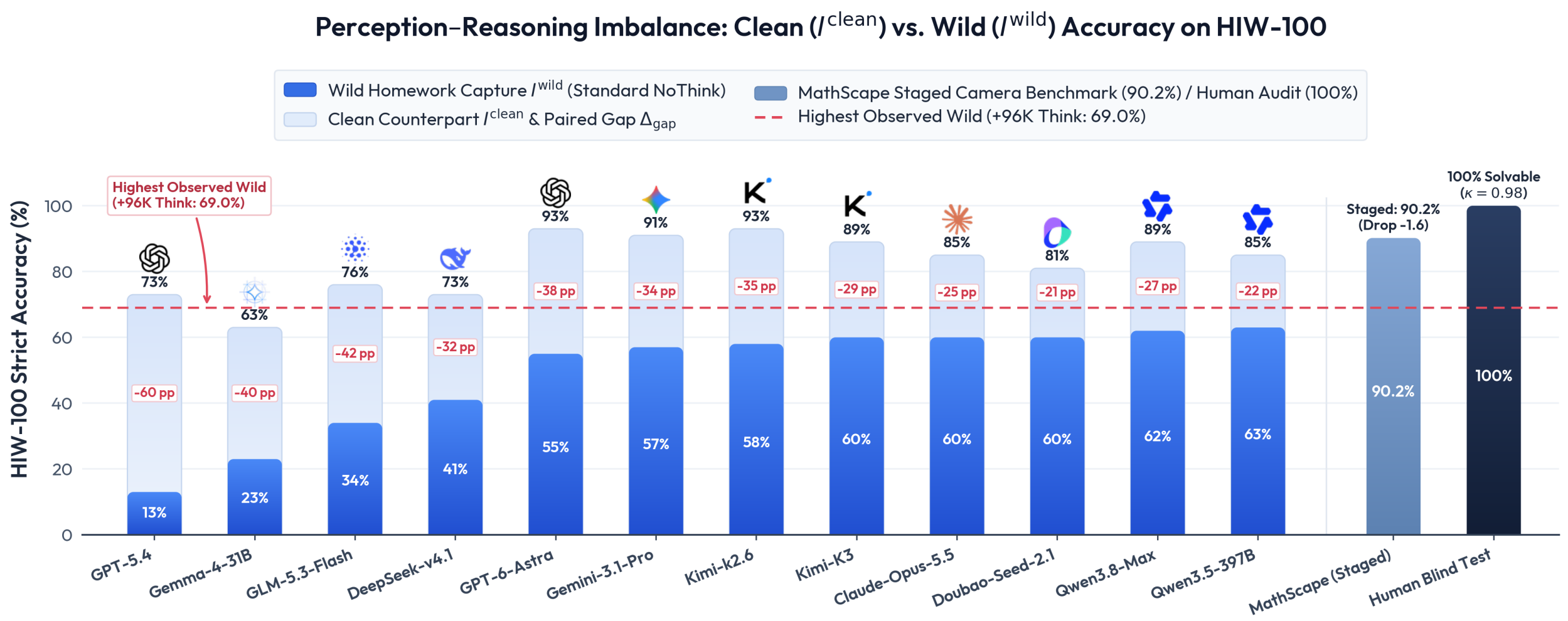

\centering
\usebox{\coverplot}
\caption{\textbf{The clean--wild performance gap on \textsc{HIW-100}.}
Stacked bars compare standard-inference (\texttt{NoThink}) strict accuracy on digital question-bank images $I^{\text{clean}}$ and student photographs $I^{\text{wild}}$ across $12$ representative MLLMs (paired drops of $21\text{--}60\,\text{pp}$), alongside the staged camera benchmark \textsc{MathScape} and $100\%$ human blind solvability ($\kappa=0.98$). The dashed line marks the highest wild-image accuracy observed across all $15$ models under extended reasoning ($+96\text{K}$ Think, $69.0\%$).}
\label{fig:teaser}
\end{figure}
\clearpage

\section{Introduction}
\label{sec:intro}

Multimodal large language models (MLLMs) have made substantial progress on scientific and mathematical reasoning, including problems that require interpreting diagrams and constructing multi-step solutions~\cite{achiam2023gpt4,reid2024gemini,bai2023qwen,wang2024qwen2vl}.
Yet the ability to solve a complex problem does not ensure that a model can reliably read its premises from an everyday photograph.
A shadow can obscure a fraction, a rotated circuit can lead to a polarity error, and handwritten scratchwork can be mistaken for part of the question. Such mistakes occur before the intended derivation can proceed, and additional reasoning may propagate an incorrect premise rather than correct it. We term this mismatch between advanced reasoning and fragile visual perception the \textit{Perception--Reasoning Imbalance} (Figure~\ref{fig:teaser}). Understanding this imbalance requires evaluating both whether a model can solve a problem and whether it can recover the information needed to solve it under realistic capture conditions.

Existing benchmarks provide complementary but incomplete views of this challenge.
Multimodal STEM benchmarks assess demanding problem solving~\cite{lu2024mathvista,wang2024mathvision,he2024olympiadbench,qiao2024wemath}, but evaluating a problem in a single visual form does not reveal how its solution depends on image quality.
Real-world VQA benchmarks broaden coverage of natural images~\cite{xai2024realworldqa,lu2024wildvision,jiang2026notevqa}, while typically lacking a corresponding clean version for direct comparison.
Visual diagnostic suites probe basic perceptual skills~\cite{chen2026babyvision,fu2024blink,tong2024eyes}, but our focus is how failures in these skills affect subsequent multi-step reasoning.
Paired camera benchmarks, including \textsc{MathScape}~\cite{liang2024mathscape} and \textsc{MathReal}~\cite{feng2025mathreal}, offer a closer setting.
We extend this line of evaluation to student homework photographs in which rotation, uneven illumination, and intrusive handwritten annotations occur together (Table~\ref{tab:comparison}).

Everyday homework offers a useful setting for studying this imbalance: many photographed questions have corresponding digital versions, and small errors in reading a symbol or spatial relation can change the required solution.
We introduce Homework in the Wild (\textsc{HIW-100}), comprising $100$ homework problem groups with $100$ image pairs drawn from student submissions and a digital question bank.
This design supports comparison of corresponding problems across capture conditions, while edition and framing differences limit interpretation of the aggregate gap as a purely perceptual effect.

Across $15$ frontier MLLMs, standard-inference accuracy drops by $21.0\text{--}60.0$ percentage points, with a mean decline of $33.9\%$ (Figure~\ref{fig:teaser} and Table~\ref{tab:std_leaderboard}). Higher clean-image accuracy does not consistently translate into higher accuracy in photographs. Extended reasoning, with budgets up to $96\mathrm{K}$ tokens where supported or provider-specific maximum reasoning settings otherwise, improves some models but leaves substantial gaps. The highest observed wild-image accuracy is $69.0\%$, and some models regress by up to $13.0\%$. These findings show that the improvements of additional reasoning depend on the model and do not reliably overcome the difficulties introduced by real-world capture.

To understand the remaining errors, we audit $288$ clean-correct/wild-incorrect responses across $13$ models ($76$ unique problems).
Perceptual errors appear in $87.8\%$ of these audited responses and involve three recurring difficulties: \textit{glyph recognition},
\textit{spatial relation binding}, and \textit{distinguishing printed content from student annotations}. Attention analysis on Qwen3.5-397B-A17B~\cite{team2026qwen3} reveals how attention to printed and handwritten regions changes across selected decoder layers.
Image interventions provide further evidence: correcting image orientation and removing handwriting together restore correct answers in the evaluated cases. Together, the behavioral audit, attention analysis, and image interventions connect observed failures to specific perceptual difficulties and suggest improvements.

\begin{table}[!htbp]
\centering
\caption{\textbf{Cross-benchmark comparison} of \textsc{HIW-100}, STEM reasoning, visual diagnostic, and camera-captured datasets.}
\label{tab:comparison}
\small
\setlength{\tabcolsep}{7pt}
\renewcommand{\arraystretch}{1.12}
\begin{tabular}{@{}llcccc@{}}
\toprule
\rowcolor{rossGroupTint}
\textbf{\color{abyss}Benchmark} & \textbf{\color{abyss}Visual Manifold} & \textbf{\color{abyss}1:1 Twin} & \textbf{\color{abyss}$\mathcal{R}$ Control} & \textbf{\color{abyss}Clutter} & \textbf{\color{abyss}$\Delta_{\text{gap}}$ (pp)} \\
\midrule
\textsc{MathVista}~\cite{lu2024mathvista} / \textsc{Vision}~\cite{wang2024mathvision} & Digital crops & \xmark & Coupled & \xmark & --- \\
\textsc{OlympiadBench}~\cite{he2024olympiadbench} & Clean renders & \xmark & Coupled & \xmark & --- \\
\textsc{BabyVision}~\cite{chen2026babyvision} / \textsc{BLINK}~\cite{fu2024blink} & Visual puzzles & \xmark & $\mathcal{R}\to 0$ & \xmark & --- \\
\textsc{MathScape}~\cite{liang2024mathscape} (1,319) & Co-op upright & \cmark & Shared GT & Min. & \textbf{0.2--1.6} \\
\textsc{MathReal}~\cite{feng2025mathreal} (175) & User photos & \cmark & Shared GT & Rot./shad./ink & \textbf{1.7--6.9} \\
\midrule
\rowcolor{covercream}
\textbf{\color{abyss}\textsc{HIW-100} (Ours)} & \textbf{Uncoop.\ desks} & \gain{100\%} & \gain{Own-Side Gold} & \loss{61\% Intrusive} & \loss{21--60} \\
\bottomrule
\end{tabular}
\end{table}

Motivated by these findings, we develop \textit{Endogenous Counterfactual Perceptual Self-Alignment (ECPSA)}. The method uses a model's own verified solutions to clean images as supervision for both clean and synthetically degraded views, without an external teacher model. From $2{,}500$ public problems, we construct $5{,}000$ training views that encourage the model to produce a correct solution despite changes in visual presentation. On \textsc{HIW-100}, self-alignment improves wild-image accuracy by $7.0\text{--}9.0\%$ and reduces the clean--wild gap by $23.7\%\text{--}31.6\%$, accompanied by a $2.0\text{--}3.0\%$ decline in clean-image accuracy. The absolute gain on photographs demonstrates improved performance under natural capture conditions, while the clean-image decline highlights a trade-off that gap reduction alone would obscure.

Our primary contributions are threefold:
\begin{enumerate}
    \item \textbf{A paired benchmark for perceptual robustness.} We introduce \textsc{HIW-100}, comprising $100$ homework problem groups with paired student photographs and digital versions. Blind assessment confirms that the photographs are human-legible, while image-specific reference answers account for differences in printed content.
    \item \textbf{Evaluation and diagnosis of the perception--reasoning imbalance.} Across $15$ MLLMs, we reveal substantial clean--wild accuracy gaps that extended reasoning does not close. Combining error audits, attention probes, and targeted image interventions, we characterize failures in glyph recognition, spatial relation binding, and separation of printed content from student annotations.
    \item \textbf{Perceptual self-alignment using verified solutions.} ECPSA trains on a model's own verified solutions paired with clean and synthetically degraded images, without an external teacher. For example, it improves wild-image accuracy by $7.0\text{--}9.0\,\text{pp}$ on Qwen3.6-35B-A3B~\cite{team2026qwen3}.
\end{enumerate}

\section{\textsc{HIW-100}: A Paired Benchmark for Perceptual Robustness}
\label{sec:benchmark}

In multimodal problem solving, visual perception $\mathcal{P}(I)$ extracts information from images, while symbolic reasoning $\mathcal{R}$ integrates this information with the textual input $T$. Conceptually, observed accuracy can be expressed as $\text{Acc}(I,T)=f(\mathcal{P}(I),T,\mathcal{R})$, highlighting the joint contribution of perception and reasoning to task performance.
STEM benchmarks centered on clean digital images assess problem solving under favorable visual conditions, whereas visual diagnostic suites such as \textsc{BabyVision}~\cite{chen2026babyvision} and \textsc{BLINK}~\cite{fu2024blink} emphasize basic perceptual skills. These settings provide limited evidence about how visual degradation affects multi-step reasoning or whether extended reasoning can compensate for perceptual errors.
To investigate this interaction, we introduce a \textit{paired clean--wild evaluation} framework (Table~\ref{tab:comparison}), matching digital question-bank images $I_i^{\text{clean}}$ with corresponding student photographs $I_i^{\text{wild}}$.
The pairs share problem structure, while image-specific reference answers account for differences in printed content and visible sub-questions.
This design supports comparison across capture conditions without assuming identical reasoning difficulty.

\begin{figure}[!ht]
  \centering
  \captionsetup{width=0.86\linewidth}
  \includegraphics[width=0.84\linewidth]{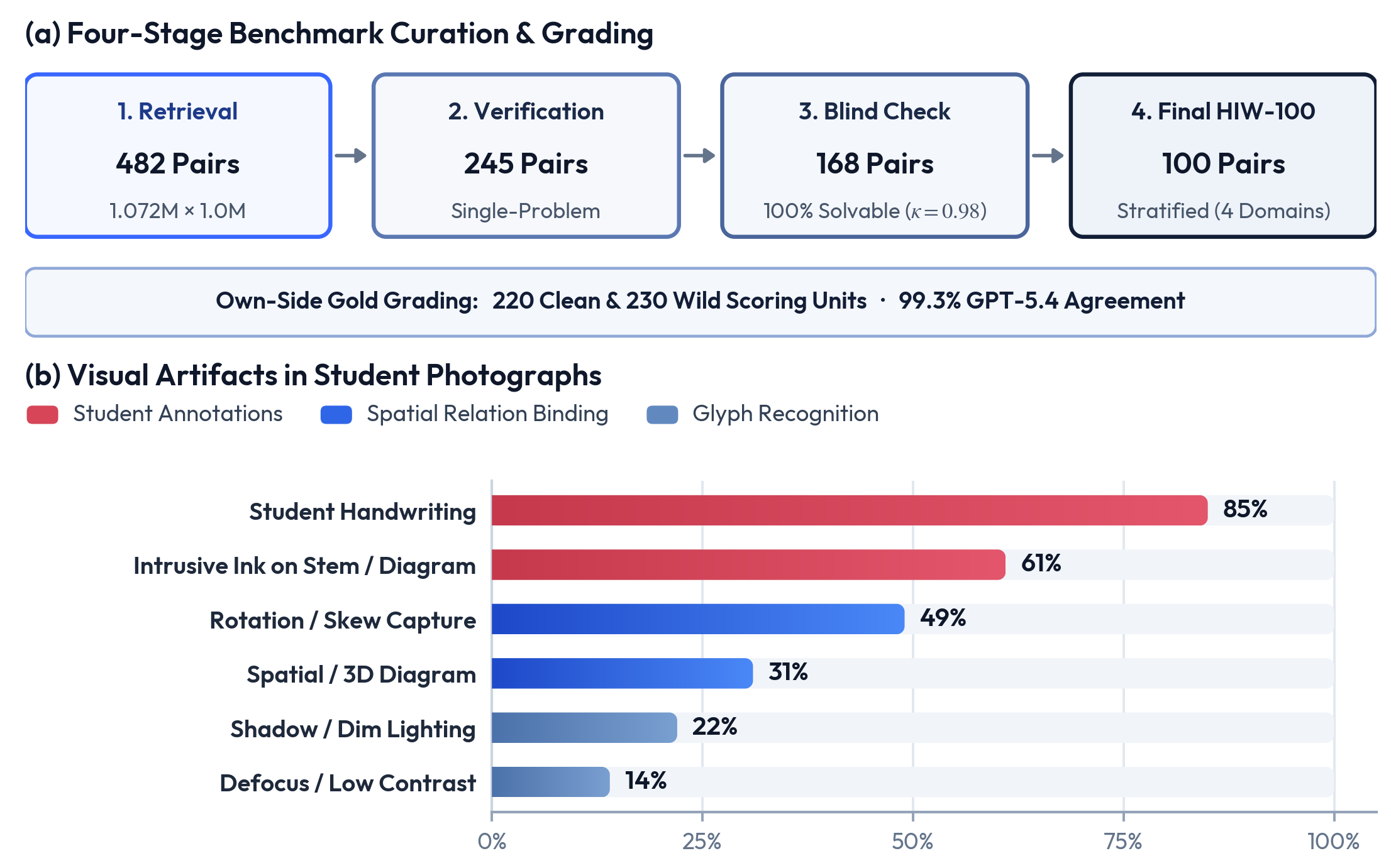}
  \caption{\textbf{\textsc{HIW-100}: Dataset Curation and Characteristics.}
    \textbf{(a)} Data curation pipeline yielding $100$ paired problem groups, with $99.3\%$ agreement between GPT-5.4 and human grading.
    \textbf{(b)} Co-occurring visual artifacts in student photographs.}
  \label{fig:benchmark_overview}
\end{figure}

\subsection{Data Curation and Blind Assessment}
\label{sec:curation_funnel}

Homework provides a useful setting for studying the perception--reasoning imbalance: digital counterparts enable paired evaluation, while small errors in reading a symbol or spatial relation can alter the subsequent derivation. For example, misreading ``$-1\frac{3}{5}$'' as ``$-1\frac{2}{5}$'', reversing a circuit component's polarity, or treating student scratchwork as part of the question changes the premises available to the model.
We curate the benchmark in four stages to identify corresponding problems and retain photographs with complete human-readable premises (Figure~\ref{fig:benchmark_overview}a):
\begin{enumerate}
    \item \textit{Candidate retrieval}. Matching $1.072$ million mobile homework queries against a question bank of $1.0$ million items yields $482$ candidate pairs.
    \item \textit{Pair verification}. Manual review removes retrieval mismatches and photographs containing multiple problems, retaining $245$ pairs.
    \item \textit{Blind transcription}. Two STEM graduate annotators independently transcribe the photographs and check premise completeness without seeing the clean versions. This stage retains $168$ candidates, replacing frame-clipped captures with corresponding photographs containing complete premises.
    \item \textit{Final selection}. Stratification across educational levels yields $100$ image pairs. The subject distribution is mathematics ($73\%$), structured reading ($19\%$), physics ($3\%$), and university-level EE/CS/biology ($5\%$).
\end{enumerate}

All retained problems are judged solvable from the photographs in the blind assessment. Annotators rate $80\%$ as crisp, $15\%$ as moderately legible, and $5\%$ as requiring closer inspection. Inter-annotator agreement on sub-question solvability and visual artifact labels reaches Cohen's $\kappa=0.98$ (Appendix~\ref{sec:suppl_human}). This assessment verifies that humans can recover the necessary premises from the photographs; it does not measure their accuracy in solving the problems.

The selected photographs present three recurring perceptual challenges (Figure~\ref{fig:benchmark_overview}b). \textit{Glyph recognition} is affected by shadows or dim lighting ($22\%$) and defocus or low contrast ($14\%$). \textit{Spatial relation binding} is challenged by rotation or skew ($49\%$), including in problems with spatial or 3D diagrams ($31\%$). \textit{Separating printed content from student annotations} is necessary when handwriting overlaps the question: student ink appears in $85\%$ of the photographs and intrudes into question text or diagrams in $61\%$. These characteristics can co-occur, so their percentages do not sum to $100\%$.

\paragraph{Authorization and release.}
The wild photographs are sampled from an educational query corpus permitting de-identified research use; two annotators tightly cropped every image to remove all PII (names, headers, IDs, faces, desk backgrounds). All $100$ de-identified pairs and Own-Side Gold rubrics are publicly released for research use on \href{https://huggingface.co/datasets/AllSpark-Research/HIW-100}{Hugging Face}, and the evaluation, probing, and ECPSA code is available on \href{https://github.com/AllSpark-Research/HIW-100}{GitHub}.

\subsection{Image-Specific Answers and Grading}
\label{sec:own_side_gold}

\begin{table}[!t]
\centering
\caption{\textbf{Paired evaluation of $15$ MLLMs on \textsc{HIW-100}.} Every entry evaluates a single deterministic run (\texttt{temperature=0}) over all $N=100$ pairs ($100/100$ binary denominator, Eq.~\eqref{eq:acc}), grading empty, truncated, or refusal outputs as incorrect. Models are sorted by clean-image \texttt{NoThink} accuracy; \texttt{+96K Think} uses budgets up to $96\text{K}$ tokens or provider maximums (Appendix~\ref{sec:suppl_models}). Accuracy and retention are in \%; gaps and gains are in pp.}
\label{tab:std_leaderboard}
\resizebox{\linewidth}{!}{%
\setlength{\tabcolsep}{3.6pt}
\renewcommand{\arraystretch}{1.12}
\begin{tabular}{@{}ll|cccccc|cccccc@{}}
\toprule
\rowcolor{rossGroupTint}
 & & \multicolumn{6}{c|}{\textbf{\color{abyss}Standard Direct Inference (\texttt{NoThink})}} & \multicolumn{6}{c}{\textbf{\color{abyss}Extended Test-Time Reasoning (\texttt{+96K Think})}} \\
\rowcolor{rossGroupTint}
\multirow{-2}{*}{\textbf{\color{abyss}Model}} & \multirow{-2}{*}{\textbf{\color{abyss}Architecture/Category}} & \textbf{\color{abyss}$\text{Acc}_{\text{clean}}^{\text{std}}\uparrow$} & \textbf{\color{abyss}$\text{Acc}_{\text{wild}}^{\text{std}}\uparrow$} & \textbf{\color{abyss}$\Delta_{\text{gap}}^{\text{std}}\downarrow$} & \textbf{\color{abyss}$\mathcal{R}_{\text{ret}}^{\text{std}}\uparrow$} & \textbf{\color{abyss}$\text{Unit}_{\text{clean}}\uparrow$} & \textbf{\color{abyss}$\text{Unit}_{\text{wild}}\uparrow$} & \textbf{\color{abyss}$\text{Acc}_{\text{clean}}^{\text{think}}\uparrow$} & \textbf{\color{abyss}$\text{Acc}_{\text{wild}}^{\text{think}}\uparrow$} & \textbf{\color{abyss}$\Delta_{\text{think}}\uparrow$} & \textbf{\color{abyss}$\Delta_{\text{gap}}^{\text{think}}\downarrow$} & \textbf{\color{abyss}$\mathcal{R}_{\text{ret}}^{\text{think}}\uparrow$} & \textbf{\color{abyss}Think Chars} \\
\midrule
\text{Kimi-k2.6}~\cite{moonshot2026kimik26} & Proprietary Flagship & \textbf{93.0} & 58.0 & \loss{35.0} & 62.4 & \textbf{95.0} & 72.2 & 81.0 & 55.0 & \loss{-3.0} & 26.0 & 67.9 & 7,984 \\
\text{GPT-6-Astra}~\cite{openai2026gpt6astra} & Commercial Flagship & \textbf{93.0} & 55.0 & \loss{38.0} & 59.1 & 94.5 & 70.4 & \textbf{96.0} & 60.0 & \gain{+5.0} & 36.0 & 62.5 & Hidden \\
\text{Gemini-3.1-Pro}~\cite{google2026gemini31pro} & Commercial Flagship & 91.0 & 57.0 & \loss{34.0} & 62.6 & 93.6 & 71.7 & 77.0 & 44.0 & \loss{-13.0} & 33.0 & 57.1 & 4,231 \\
\rowcolor{covercream}
\text{Qwen3.8-Max}~\cite{qwen2026qwen38max} & Proprietary Flagship & 89.0 & 62.0 & 27.0 & 69.7 & 92.3 & 75.7 & 87.0 & \textbf{69.0} & \gain{+7.0} & \gain{18.0} & \gain{79.3} & 7,171 \\
\text{Kimi-K3}~\cite{moonshot2026kimik3} & Proprietary Flagship & 89.0 & 60.0 & 29.0 & 67.4 & 91.8 & 74.3 & 91.0 & 63.0 & \gain{+3.0} & 28.0 & 69.2 & 7,981 \\
\rowcolor{covercream}
\text{Qwen3.5-397B-A17B}~\cite{team2026qwen3} & Open-Weight MoE  & 85.0 & \textbf{63.0} & \gain{22.0} & \gain{74.1} & 90.0 & \textbf{76.5} & 84.0 & 62.0 & \loss{-1.0} & 22.0 & 73.8 & 10,090 \\
\text{Claude-Opus-5.5}~\cite{anthropic2026claudeopus55} & Commercial Flagship & 85.0 & 60.0 & 25.0 & 70.6 & 89.5 & 73.9 & 89.0 & 60.0 & $+0.0$ & 29.0 & 67.4 & 505 \\
\text{Doubao-Seed-2.1-Pro}~\cite{bytedance2026seed21} & Proprietary Flagship & 81.0 & 60.0 & \gain{21.0} & \gain{74.1} & 87.3 & 73.5 & 83.0 & 57.0 & \loss{-3.0} & 26.0 & 68.7 & 1,980 \\
\midrule
\text{Qwen3.8-Flash-Next}~\cite{qwen2026qwen38flashnext} & Proprietary Flash & 77.0 & 47.0 & 30.0 & 61.0 & 84.5 & 64.8 & 87.0 & 62.0 & \gain{+15.0} & 25.0 & 71.3 & 4,164 \\
\text{GLM-5.3-Flash}~\cite{zai2026glm53flash} & Proprietary Flash & 76.0 & 34.0 & \loss{42.0} & 44.7 & 83.2 & 54.3 & 78.0 & 36.0 & \gain{+2.0} & \loss{42.0} & 46.2 & \textbf{15,051} \\
\text{Qwen3.6-35B-A3B}~\cite{qwen2026qwen36} & Open-Weight MoE & 74.0 & 36.0 & \loss{38.0} & 48.6 & 82.3 & 56.5 & 77.0 & 46.0 & \gain{+10.0} & 31.0 & 59.7 & 4,019 \\
\text{DeepSeek-v4.1-flash}~\cite{deepseek2026v41flash} & Open-Weight MoE & 73.0 & 41.0 & 32.0 & 56.2 & 81.4 & 59.6 & 73.0 & 45.0 & \gain{+4.0} & 28.0 & 61.6 & 12,632 \\
\text{GPT-5.4}~\cite{openai2026gpt54} & Commercial Baseline & 73.0 & 13.0 & \loss{60.0} & 17.8 & 80.9 & 33.5 & 84.0 & 30.0 & \gain{+17.0} & \loss{54.0} & 35.7 & Hidden \\
\text{Qwen3.5-35B-A3B-Instruct}~\cite{team2026qwen3} & Open-Weight MoE  & 70.0 & 34.0 & \loss{36.0} & 48.6 & 79.1 & 53.9 & 75.0 & 45.0 & \gain{+11.0} & 30.0 & 60.0 & 3,615 \\
\text{Gemma-4-31B-IT}~\cite{google2026gemma4} & Open-Weight Dense & 63.0 & 23.0 & \loss{40.0} & 36.5 & 73.6 & 44.8 & 69.0 & 33.0 & \gain{+10.0} & 36.0 & 47.8 & 8,749 \\
\midrule
\rowcolor{rossGroupTint}
\emph{Top-8 Flagship Mean} & --- & \emph{88.3} & \emph{59.4} & \emph{28.9} & \emph{67.5} & \emph{91.8} & \emph{73.5} & \emph{86.0} & \emph{58.8} & \emph{$-0.6$} & \emph{27.2} & \emph{68.2} & --- \\
\rowcolor{rossGroupTint}
\emph{All 15 Models Mean} & --- & \emph{80.8} & \emph{46.9} & \emph{33.9} & \emph{56.9} & \emph{86.6} & \emph{63.7} & \emph{82.1} & \emph{51.1} & \gain{+4.3} & \emph{30.9} & \emph{61.9} & --- \\
\bottomrule
\end{tabular}%
}
\end{table}

The clean and photographed versions cannot always share a reference answer. Edition differences alter coefficients or option labels in $39\%$ of pairs, and framing changes the visible set of sub-questions in $5\%$; $56\%$ have identical reference answers across sides. Moreover, $34\%$ of problems contain multiple sub-questions. The grading routes comprise subjective proofs or derivations ($52\%$), objective answers ($40\%$), and mixed items ($8\%$).

Under our proposed \textit{Own-Side Gold} protocol (Appendix~\ref{sec:suppl_judge}), experts independently annotate each image based on its visible printed content. They divide the problems into $220$ clean and $230$ wild scoring units, each with a reference answer or step-wise grading rubric. This ensures that responses are evaluated against the content of the input image, accounting for differences in coefficients, option labels, and visible sub-questions. Separate reference answers resolve grading mismatches but do not ensure equal reasoning difficulty or identical sub-question coverage.

A hybrid GPT-5.4~\cite{openai2026gpt54} judge (\texttt{temperature=0}) checks answer equivalence for objective units and evaluates subjective units against the expert rubrics. Handwriting within the image is excluded from the model's response. A deterministic validation step checks that returned unit identifiers and aggregate verdicts follow the grading schema (Appendix~\ref{sec:suppl_judge}). Across $6{,}000$ outputs spanning $15$ models, two image conditions, and two inference regimes, the judge achieves $99.3\%$ agreement with human grading, compared with $75.8\%$ when reference answers are shared across sides.

\section{Evaluating Perceptual Robustness}
\label{sec:experiments}

\subsection{Evaluation Setup and Metrics}
\label{sec:metrics}

We evaluate $15$ proprietary and open-weight MLLMs: $8$ frontier flagships (GPT-6-Astra~\cite{openai2026gpt6astra}, Kimi-k2.6~\cite{moonshot2026kimik26}, Gemini-3.1-Pro~\cite{google2026gemini31pro}, Qwen3.8-Max~\cite{qwen2026qwen38max}, Kimi-K3~\cite{moonshot2026kimik3}, Qwen3.5-397B-A17B~\cite{team2026qwen3}, Claude-Opus-5.5~\cite{anthropic2026claudeopus55}, Doubao-Seed-2.1-Pro~\cite{bytedance2026seed21}), $3$ frontier-flash models (Qwen3.8-Flash-Next~\cite{qwen2026qwen38flashnext}, GLM-5.3-Flash~\cite{zai2026glm53flash}, DeepSeek-v4.1-flash~\cite{deepseek2026v41flash}), and $4$ mid-sized/baseline models (Qwen3.6-35B-A3B~\cite{qwen2026qwen36}, Qwen3.5-35B-A3B-Instruct~\cite{team2026qwen3}, Gemma-4-31B-IT~\cite{google2026gemma4}, GPT-5.4~\cite{openai2026gpt54})---under \texttt{NoThink} and \texttt{+96K Think} on our proposed \textsc{HIW-100} (Figure~\ref{fig:teaser} and Table~\ref{tab:std_leaderboard}).

\paragraph{Accuracy.}
For $N=100$ problem groups, let $m\in\{\text{std},\text{think}\}$ denote the inference regime. For side $s\in\{\text{clean},\text{wild}\}$, let $K_{i,s}$ be the number of scoring units in group $i$, and let $z_{i,s,k}^{(m)}\in\{0,1\}$ indicate whether unit $k$ passes its rubric. Strict problem correctness $y_{i,s}^{(m)}=1$ requires every unit to pass and no refusal. We report both problem-level and unit-level accuracy:
\begin{equation}
\text{Acc}_s^{(m)} = \frac{1}{N}\sum_{i=1}^{N} y_{i,s}^{(m)}, \qquad
\text{Acc}_{s,\text{unit}}^{(m)} = \frac{\sum_{i,k} z_{i,s,k}^{(m)}}{\sum_{i=1}^{N} K_{i,s}}.
\label{eq:acc}
\end{equation}
Problem-level accuracy weights each group equally, whereas unit-level accuracy weights each sub-question equally. Since the two sides contain different numbers of scoring units, unit accuracy is computed separately for each side. Every cell in Table~\ref{tab:std_leaderboard} reports a single deterministic run (\texttt{temperature=0}) evaluated over all $N=100$ groups ($100/100$ binary denominator); empty, truncated, or refusal outputs are scored $y_{i,s}^{(m)}=0$ without sample exclusion.

\paragraph{Clean--wild gap and retention.}
We measure the absolute performance difference and the fraction of clean accuracy retained on photographs:
\begin{equation}
\Delta_{\text{gap}}^{(m)} = \text{Acc}_{\text{clean}}^{(m)} - \text{Acc}_{\text{wild}}^{(m)}, \qquad
\mathcal{R}_{\text{ret}}^{(m)} = \frac{\text{Acc}_{\text{wild}}^{(m)}}{\text{Acc}_{\text{clean}}^{(m)}}.
\label{eq:gap_ret}
\end{equation}
The equations use proportions. In tables, accuracies and retention are multiplied by $100$ and reported as percentages; accuracy differences are multiplied by $100$ and reported in percentage points (pp).

\paragraph{Extended-reasoning gain and failure audit.}
The change in wild-image accuracy is $\Delta_{\text{think}}=\text{Acc}_{\text{wild}}^{\text{think}}-\text{Acc}_{\text{wild}}^{\text{std}}$. To examine failures associated with the photographed input, we select responses for audit from the set
\begin{equation}
\mathcal{D}^{(m)}(\mathcal{M})=
\{i\mid y_{i,\text{clean}}^{(m)}=1,\;y_{i,\text{wild}}^{(m)}=0\}.
\label{eq:dropset}
\end{equation}
Membership identifies a paired failure; its cause is determined through subsequent analysis rather than assumed to be perceptual.

\paragraph{Statistical comparisons.}
Paired comparisons use exact two-sided McNemar tests on discordant problem-level outcomes and $10{,}000$-resample paired bootstrap $95\%$ confidence intervals (Appendix~\ref{sec:suppl_stats}). These tests assess performance differences between paired versions; they do not by themselves isolate the effect of visual degradation from edition or framing differences.

\subsection{Clean--Wild Performance Gaps}
\label{sec:universal_inversion}

Under standard inference, every evaluated model performs worse on photographs than on clean images, with gaps of $21.0\text{--}60.0\,\text{pp}$ and a mean gap of $33.9\,\text{pp}$ (Table~\ref{tab:std_leaderboard}). The eight flagship models achieve $81.0\%\text{--}93.0\%$ clean accuracy but only $55.0\%\text{--}63.0\%$ wild accuracy; their mean falls from $88.3\%$ to $59.4\%$. The remaining models also show substantial gaps, ranging from $30.0$ to $60.0\,\text{pp}$. Paired statistical results are reported in Appendix~\ref{sec:suppl_stats}.

Clean-image rankings also differ from those on photographs. GPT-6-Astra and Kimi-k2.6 both achieve $93.0\%$ clean accuracy, yet their wild accuracies fall to $55.0\%$ and $58.0\%$, respectively. Qwen3.5-397B-A17B achieves a lower clean score of $85.0\%$ but the highest standard-inference wild score of $63.0\%$. Thus, stronger performance on clean images does not consistently translate into stronger performance on photographs. We examine perceptual contributors to these gaps in Sections~\ref{sec:causal} and~\ref{sec:mechanism}.

\subsection{Effects of Extended Reasoning}
\label{sec:test_time_scaling}

Extended reasoning improves mean wild accuracy across all $15$ models from $46.9\%$ to $51.1\%$ ($+4.3\,\text{pp}$), but its benefits vary substantially by model (Table~\ref{tab:std_leaderboard}, right).

\paragraph{Gains on photographs.}
Qwen3.8-Max improves from $62.0\%$ to $69.0\%$ ($+7.0\,\text{pp}$), the highest wild accuracy observed in our evaluation. Qwen3.8-Flash-Next gains $15.0\,\text{pp}$, the two $35\text{B}$ Qwen models gain $10.0\text{--}11.0\,\text{pp}$, and GPT-5.4 gains $17.0\,\text{pp}$. These results show that additional reasoning can help on photographed inputs.

\paragraph{Persistent gaps.}
Despite these gains, the mean clean--wild gap remains $30.9\,\text{pp}$ across all models. Qwen3.8-Max retains an $18.0\,\text{pp}$ gap, while GLM-5.3-Flash retains a $42.0\,\text{pp}$ gap despite generating an average of $15{,}051$ reasoning characters. Among the eight flagship models, mean wild accuracy declines slightly from $59.4\%$ to $58.8\%$.

\paragraph{Regressions.}
Extended reasoning reduces wild accuracy for Gemini-3.1-Pro ($57.0\% \to 44.0\%$), Kimi-k2.6 ($58.0\% \to 55.0\%$), Doubao-Seed-2.1-Pro ($60.0\% \to 57.0\%$), and Qwen3.5-397B-A17B ($63.0\% \to 62.0\%$). The largest decline is $13.0\,\text{pp}$. The cases shown in Section~\ref{sec:overthinking} illustrate how long derivations can preserve or elaborate on a misread premise.

\subsection{Comparison with Camera-Captured Benchmarks}
\label{sec:external_validation}

We further evaluate Kimi-K3 and Qwen3.8-Flash-Next on the public paired subsets of \textsc{MathScape}~\cite{liang2024mathscape} ($N=1{,}319$) and \textsc{MathReal}~\cite{feng2025mathreal} ($N=175$), using the same inference protocol. Their respective clean--wild gaps are $1.59\,\text{pp}$ and $0.15\,\text{pp}$ on \textsc{MathScape}, and $6.90\,\text{pp}$ and $1.71\,\text{pp}$ on \textsc{MathReal}, compared with $29.0\,\text{pp}$ and $30.0\,\text{pp}$ on \textsc{HIW-100} (Figure~\ref{fig:teaser}). Note that \textsc{MathReal} collects real user-uploaded photos annotated with rotation, shadow, and handwriting, alongside a $175$-pair clean-vs.-wild and human-premise comparison. To identify where \textsc{HIW-100} diverges internally, we stratify our $14$ cached \texttt{NoThink} models by artifact and rubric structure: mean paired drops widen from $30.9\,\text{pp}$ ($N=55$) to $37.5\,\text{pp}$ ($N=45$) on audited handwriting-intrusion items (\texttt{Kimi-K3}: $31.1$ vs.\ $27.3\,\text{pp}$; \texttt{Qwen3.8-Flash-Next}: $35.6$ vs.\ $25.5\,\text{pp}$), and from $28.4\,\text{pp}$ on objective items ($N=40$) to $37.5\,\text{pp}$ on multi-step subjective/mixed items ($N=60$). Thus, intrusive handwriting overlapping problem stems or diagrams---together with fine-grained Own-Side Gold grading over multi-unit derivations---distinguishes \textsc{HIW-100} beyond generic capture noise.

\section{Characterizing Perceptual Failures}
\label{sec:causal}

To understand why models succeed on a clean image but fail on its photographed counterpart, we examine their responses for errors in reading and using the visual premises. We organize the analysis around the three perceptual challenges.

\subsection{Auditing Paired Failures}
\label{sec:audit}

We audit all $291$ clean-correct/wild-incorrect responses (Eq.~\eqref{eq:dropset}) from the frozen $13$-model standard-inference snapshot, excluding $3$ source-cropping or constraint disputes ($2$ on \texttt{\#089}, $1$ on \texttt{\#060}) to yield $N=288$ confirmed drops across $76/100$ unique problems (unexcluded perceptual rate $253/291=86.9\%$; Table~\ref{tab:taxonomy}). Two domain experts inspect clean and wild solution traces side by side against image-specific references, record the first observable error category and co-occurring factors, and adjudicate any disagreement to zero unresolved records (even per-model rates average $88.0\%$ across all $13$ models, range $66.7\%\text{--}100.0\%$). Note that this conditional distribution characterizes audited clean-pass/wild-fail drops rather than all benchmark errors.

\begin{table}[!ht]
\centering
\caption{\textbf{Error categories in $288$ audited clean-correct/wild-incorrect model responses.} Total counts include co-occurring labels; primary counts record the assigned primary error. The union counts each response once.}
\label{tab:taxonomy}
\small
\setlength{\tabcolsep}{8pt}
\renewcommand{\arraystretch}{1.12}
\begin{tabular}{@{}lcccc@{}}
\toprule
\rowcolor{rossGroupTint}
\textbf{\color{abyss}Error Category} & \textbf{\color{abyss}Total} & \textbf{\color{abyss}Total (\%)} & \textbf{\color{abyss}Primary} & \textbf{\color{abyss}Primary (\%)} \\
\midrule
I. Glyph Recognition (\texttt{glyph\_reading}) & 101 & 35.1 & 84 & 29.2 \\
II. Spatial Relation Binding (\texttt{relations}) & 99 & 34.4 & 82 & 28.5 \\
III. Printed/Handwritten Separation (\texttt{task\_source}) & 81 & 28.1 & 64 & 22.2 \\
\midrule
\rowcolor{covercream}
\textbf{\color{abyss}Any Perceptual Error} & \textbf{253} & \textbf{87.8} & --- & --- \\
\midrule
Legibility-Related Refusal (\texttt{refusal}) & 39 & 13.5 & 26 & 9.0 \\
Mathematical Reasoning (\texttt{reasoning}) & 10 & 3.5 & 4 & 1.4 \\
Output Format / Token Budget (\texttt{output\_budget}) & 6 & 2.1 & 5 & 1.7 \\
\bottomrule
\end{tabular}
\end{table}

\begin{figure}[!ht]
  \centering
  \includegraphics[width=\linewidth]{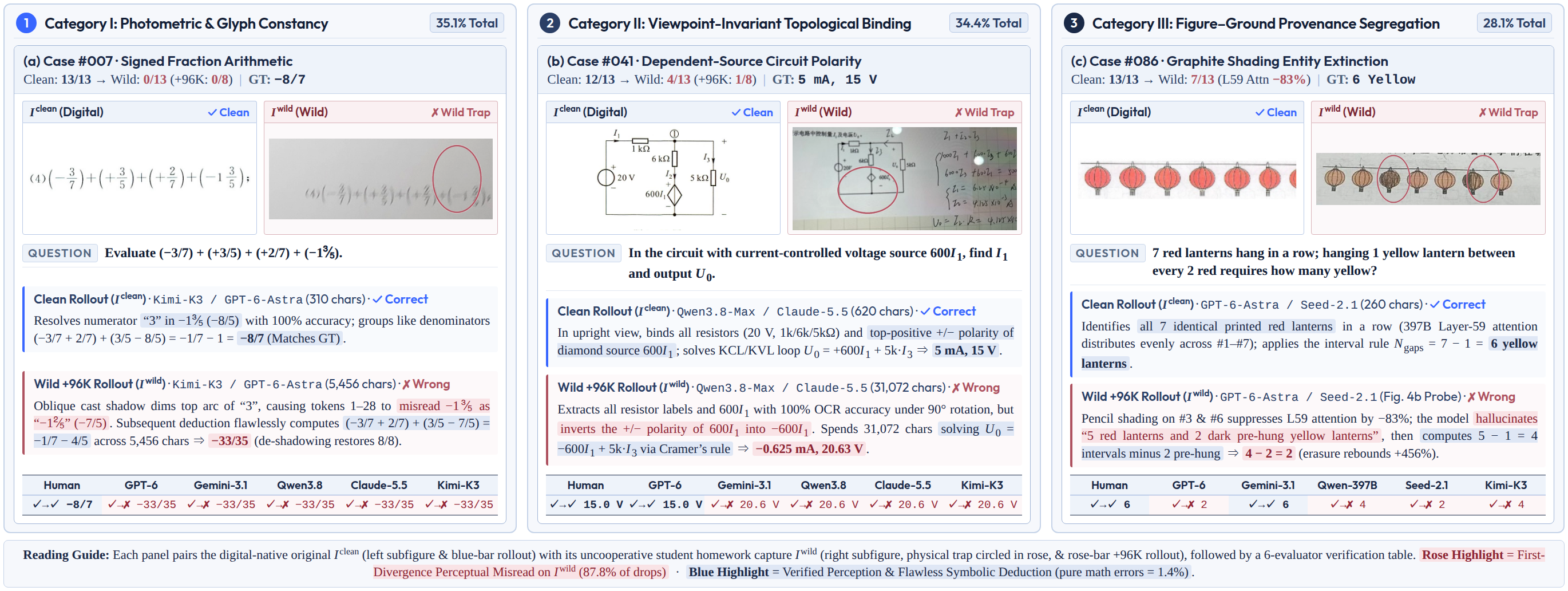}
  \caption{\textbf{Examples of perceptual failures under extended reasoning.} Each panel pairs a clean image (left) with a photograph (right; the relevant artifact is circled) and reports outcomes for six models. The examples illustrate \textbf{(a)} glyph recognition (\texttt{\#007}, shadowed fraction), \textbf{(b)} spatial relation binding (\texttt{\#041}, rotated circuit polarity), and \textbf{(c)} separation of printed content from student annotations (\texttt{\#086}, pencil-shaded lanterns).}
  \label{fig:qualitative}
\end{figure}

Perceptual errors appear in $253$ of the $288$ audited responses ($87.8\%$). Glyph recognition errors occur in $35.1\%$, spatial relation binding errors in $34.4\%$, and failures to distinguish printed content from student annotations in $28.1\%$. These labels can co-occur, so their percentages should not be summed. Mathematical reasoning errors are recorded in $10$ responses ($3.5\%$), including $4$ ($1.4\%$) assigned reasoning as the primary error.
We find no significant cross-model association between clean accuracy and resistance to spatial relation errors (Spearman $\rho=-0.08$, $p=0.79$) in the evaluated sample.

\subsection{Perceptual Errors in Extended Reasoning}
\label{sec:overthinking}

The examples in Figure~\ref{fig:qualitative} show how an incorrect visual premise can persist through a long derivation. Additional cases appear in Appendix Figure~\ref{fig:suppl_qual6}.

\paragraph{Glyph recognition.}
In the signed-fraction problem \texttt{\#007}, a shadow obscures part of the digit ``$3$'' in $-1\frac{3}{5}$. All $13$ tested standard-inference models and all $8$ tested extended-reasoning models read it as $-1\frac{2}{5}$. Subsequent derivations produce $-\frac{33}{35}$ instead of the reference answer $-\frac{8}{7}$. Local shadow removal restores correct answers in all eight tested extended-reasoning evaluations.

\paragraph{Spatial relation binding.}
In the circuit problem \texttt{\#041}, the examined responses correctly read the resistor labels and $600I_1$ but reverse the dependent source's polarity in the $90^\circ$-rotated photograph. Claude-Opus-5.5 and Qwen3.8-Max then solve equations based on that reversal, obtaining $-0.625\,\text{mA}$ and $20.63\,\text{V}$ rather than $5\,\text{mA}$ and $15\,\text{V}$.

\paragraph{Separating printed content from student annotations.}
In the lantern problem \texttt{\#086}, pencil marks on lanterns \#3 and \#6 are interpreted as part of the printed color pattern. GPT-6-Astra, Kimi-K3, and Doubao-Seed-2.1-Pro report ``5 red + 2 dark yellow'' and answer $4-2=2$, rather than $7-1=6$.

\section{Probing and Improving Perceptual Robustness}
\label{sec:mechanism}

We use attention probes and targeted image interventions to investigate the audited failures, then train a model on its own verified solutions to improve performance on photographs.

\subsection{Attention Probe Setup}
\label{sec:probe_setup}

We probe Qwen3.5-397B-A17B at vision encoder layer L23 and decoder layers L3, L31, and L59 (Appendix~\ref{sec:suppl_models}). For decoder tokens at the first observed error, we measure attention density over printed and handwritten/shaded regions. Dividing each density by the mean over $256$ randomly translated equal-area control regions gives an enrichment score with baseline $1.0\times$. These scores describe attention allocation, rather than establishing a causal mechanism.

\subsection{Attention Patterns in Perceptual Failures}
\label{sec:hijacking}

\begin{figure}[!t]
  \centering
  \includegraphics[width=0.96\linewidth]{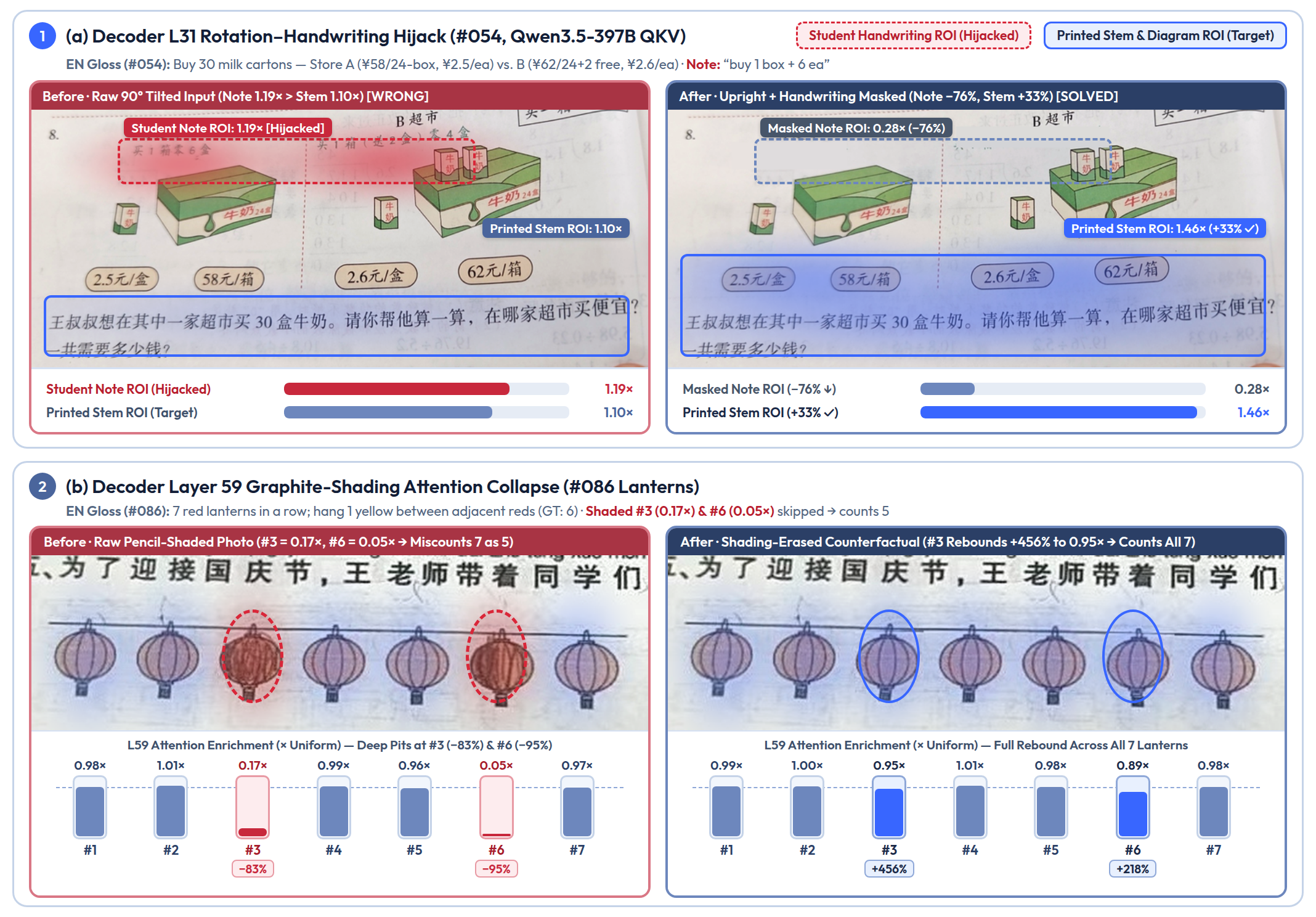}
  \caption{\textbf{Attention responses to image interventions.} On Qwen3.5-397B-A17B, \textbf{(a)} orientation correction and handwriting removal shift L31 attention from notes toward printed content (\texttt{\#054}); \textbf{(b)} removing pencil marks increases L59 attention to shaded lanterns and restores correct counting (\texttt{\#086}).}
  \label{fig:mechanism}
\end{figure}

\begin{figure}[!t]
  \centering
  \captionsetup{width=0.78\linewidth}
  \includegraphics[width=0.76\linewidth]{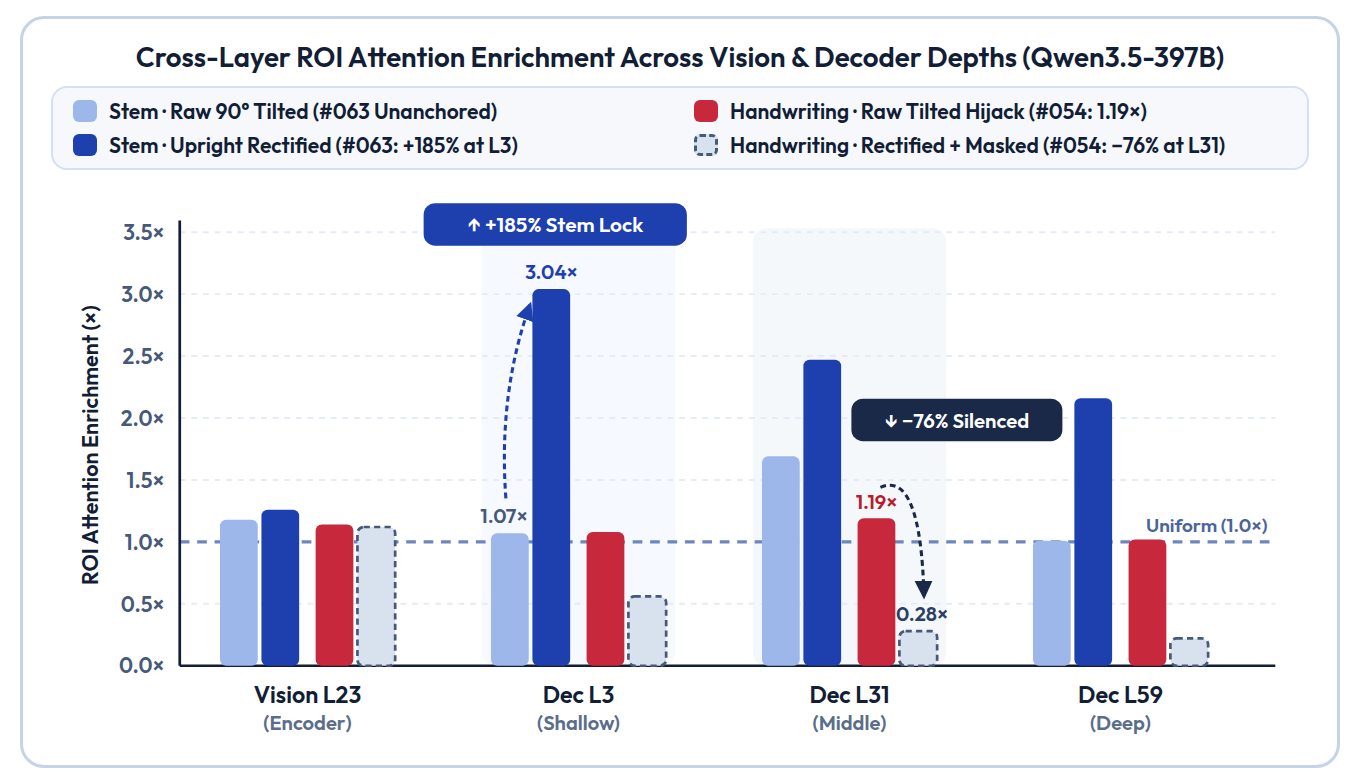}
  \caption{\textbf{Attention enrichment across selected layers of Qwen3.5-397B-A17B.}
  Values are normalized against randomly translated control regions ($1.0\times$ baseline).
  Orientation correction increases L3 enrichment at printed content in \texttt{\#063};
  joint orientation correction and handwriting removal reduce L31 enrichment at handwritten regions in \texttt{\#054}.}
  \label{fig:trajectory}
\end{figure}

The selected cases show changes in attention to printed content and student annotations across the probed layers (Figures~\ref{fig:mechanism} and~\ref{fig:trajectory}).

\paragraph{Orientation and attention to printed content.}
For \texttt{\#063}, correcting image orientation raises decoder L3 enrichment at the printed question from $1.07\times$ to $3.04\times$. Vision encoder L23 responses remain comparatively uniform across the tested orientations.

\paragraph{Attention to student annotations.}
For \texttt{\#054}, decoder L31 enrichment is $1.19\times$ at handwritten notes and $1.10\times$ at printed content. Correcting orientation and removing handwriting reduce enrichment in the handwritten region to $0.28\times$ and increase it in the printed region to $1.46\times$, alongside a correct answer. In the companion trapezoid problem \texttt{\#034}, masking an incorrect handwritten derivation reduces attention to that region by $38\%$ to $0.31\times$ and increases diagram enrichment by $69\%$ to $1.17\times$ (Appendix Figure~\ref{fig:suppl_qkv4}).

\paragraph{Attention to pencil-shaded objects.}
For \texttt{\#086}, decoder L59 enrichment is $0.17\times$ and $0.05\times$ at pencil-shaded lanterns \#3 and \#6, compared with $0.99\times$ at unshaded lantern \#4. After the marks are removed, enrichment rises to $0.95\times$ and $0.89\times$, respectively, and the predicted count changes from five to seven.

\subsection{Targeted Image Interventions and Preprocessing}
\label{sec:recovery_matrix}

\paragraph{Targeted interventions.}
We separately apply orientation correction and handwriting removal to four selected rotation--handwriting cases (\texttt{\#034, \#041, \#054, \#063}) evaluated with Kimi-K3 and Qwen3.8-Max, yielding eight model--case evaluations (Table~\ref{tab:recovery_matrix}). All eight fail on the raw photographs. Handwriting removal alone restores $6/8$ correct answers, orientation correction alone restores $7/8$, and their combination restores $8/8$. An equal-area blank-margin patch control restores $2/8$.
These results support a role for orientation and handwriting in the selected failures. The small sample and nonzero response to the control edit limit generalization beyond these cases.

\paragraph{Automatic preprocessing.}
We also evaluate three preprocessing pipelines on all $100$ wild inputs using the same live Qwen3.8-Max snapshot in standard inference (Table~\ref{tab:preproc_baselines}). This snapshot scores $68.0\%$ on raw photographs, compared with $62.0\%$ for the earlier snapshot in Table~\ref{tab:std_leaderboard}; comparisons therefore use the matched $68.0\%$ baseline.
Document enhancement (\ie, DocEnhance) combines illumination correction, contrast adjustment, and sharpening. AutoOrient uses GPT-5.4 to predict one of four right-angle orientations before rotating the image. The third pipeline applies both operations (Appendix~\ref{sec:suppl_stats}).

Their observed accuracy changes are $-4.0$, $-6.0$, and $-7.0\,\text{pp}$, respectively. None is statistically significant at the $0.05$ level: paired McNemar $p$-values are $0.48$, $0.26$, and $0.17$, and all reported $95\%$ confidence intervals include zero. Document enhancement rescues seven cases but introduces eleven failures; automatic orientation correction also rescues seven but introduces thirteen failures. Case inspection identifies amplified scratchwork, altered fine diagram strokes, and incorrect rotation decisions. These pipelines do not demonstrate an aggregate benefit in this evaluation.

\begin{table}[!ht]
\centering
\caption{\textbf{Image interventions on eight selected evaluations:} four problems (\texttt{\#034, \#041, \#054, \#063}) $\times$ two models (Kimi-K3 and Qwen3.8-Max), with a blank-margin control.}
\label{tab:recovery_matrix}
\small
\setlength{\tabcolsep}{8pt}
\renewcommand{\arraystretch}{1.12}
\begin{tabular}{@{}lcccr@{}}
\toprule
\rowcolor{rossGroupTint}
\textbf{\color{abyss}Counterfactual Intervention} & \textbf{\color{abyss}Orientation} & \textbf{\color{abyss}Handwriting} & \textbf{\color{abyss}Solved} & \textbf{\color{abyss}Acc (\%)} \\
\midrule
0. Raw Wild Input (Baseline) & Tilted $90^\circ$ & Intrusive Ink & $0/8$ & \loss{0.0\%} \\
1. Blank-Margin Patch Control & Tilted $90^\circ$ & Intrusive Ink & $2/8$ & \loss{25.0\%} \\
2. Handwriting-Mask Only & Tilted $90^\circ$ & Masked & $6/8$ & 75.0\% \\
3. Upright-Rectification Only & Upright $0^\circ$ & Intrusive Ink & $7/8$ & 87.5\% \\
\rowcolor{covercream}
\textbf{\color{abyss}4. Joint Correction} & \textbf{Upright $0^\circ$} & \textbf{Masked} & \textbf{8 / 8} & \gain{100.0\%} \\
\bottomrule
\end{tabular}
\end{table}

\begin{table}[!ht]
\centering
\caption{\textbf{Automatic preprocessing on \textsc{HIW-100}} ($N=100$), using a matched live Qwen3.8-Max snapshot. Accuracies are percentages; changes are in pp. $+g/-l$: rescues/new failures (McNemar $p$). I--III: perceptual categories.}
\label{tab:preproc_baselines}
\small
\setlength{\tabcolsep}{6pt}
\renewcommand{\arraystretch}{1.12}
\begin{tabular}{@{}lccccccc@{}}
\toprule
\rowcolor{rossGroupTint}
\textbf{\color{abyss}Front-End Pipeline} & \textbf{\color{abyss}Wild} & \textbf{\color{abyss}Unit} & \textbf{\color{abyss}$\Delta_{\text{wild}}$} & \textbf{\color{abyss}$+g/-l$ ($p$)} & \textbf{\color{abyss}Prim.\ I} & \textbf{\color{abyss}Prim.\ II} & \textbf{\color{abyss}Prim.\ III} \\
\midrule
\rowcolor{covercream}
\textbf{0. Raw Wild Input} & \textbf{68.0} & \textbf{80.5} & 0.0 & --- & 78.9 & \textbf{55.6} & 73.9 \\
1. {DocEnhance} (Deshadow+Sharp) & 64.0 & 73.5 & \loss{-4.0} & $+7/-11$ ($0.48$) & 81.6 & 48.1 & 73.9 \\
2. {AutoOrient} (4-Way OSD) & 62.0 & 67.4 & \loss{-6.0} & $+7/-13$ ($0.26$) & \textbf{84.2} & 51.9 & \textbf{80.4} \\
3. {AutoOrient + DocEnhance} & 61.0 & 77.2 & \loss{-7.0} & $+6/-13$ ($0.17$) & 81.6 & \textbf{55.6} & 73.9 \\
\bottomrule
\end{tabular}
\end{table}

\subsection{Perceptual Self-Alignment}
\label{sec:method}

The intervention results motivate training the model to recover relevant premises despite changes in visual presentation. We introduce \textit{Endogenous Counterfactual Perceptual Self-Alignment (ECPSA)}, which uses a model's own verified clean-image solutions as supervision for both clean and synthetically degraded views, without an external teacher model.

\begin{table}[!ht]
\centering
\caption{\textbf{ECPSA on Qwen3.6-35B-A3B}, trained on $5{,}000$ views for one epoch. C/W: clean/wild accuracy (\%); gaps and gains: pp; recovery: fraction of baseline paired failures corrected. Negative relative gap changes indicate reduction. Subsets can overlap.}
\label{tab:ecpsa}
\small
\setlength{\tabcolsep}{6pt}
\renewcommand{\arraystretch}{1.06}
\begin{tabular}{@{}lcccccc@{}}
\toprule
\rowcolor{rossGroupTint}
\textbf{\color{abyss}Subset / Regime} & \textbf{\color{abyss}$N$ (Drops)} & \textbf{\color{abyss}Base C/W ($\Delta_{\text{gap}}$)} & \textbf{\color{abyss}Aligned C/W ($\Delta_{\text{gap}}$)} & \textbf{\color{abyss}$\Delta_{\text{wild}}\uparrow$} & \textbf{\color{abyss}$\Delta\text{Gap}_{\text{rel}}\downarrow$} & \textbf{\color{abyss}Recov.} \\
\midrule
\rowcolor{covercream}
\textbf{Overall (Uniform LR)} & 100 (41) & 74.0/36.0 (38.0) & 72.0/43.0 (29.0) & \gain{+7.0} & \gain{-23.7\%} & \gain{34.1\%} \\
\textbf{1. Single-Factor} & 38 (18) & 76.3/36.8 (39.5) & 76.3/\textbf{52.6} (\textbf{23.7}) & \gain{+15.8} & \gain{-40.0\%} & \gain{44.4\%} \\
\textbf{2. Prim.\ I (Glyph)} & 38 (15) & 79.0/44.7 (34.2) & 84.2/\textbf{55.3} (\textbf{28.9}) & \gain{+10.5} & \gain{-15.4\%} & \gain{40.0\%} \\
\textbf{3. Prim.\ II (Relations)} & 27 (16) & 63.0/14.8 (48.1) & 55.6/18.5 (37.0) & \gain{+3.7} & \gain{-23.1\%} & \gain{25.0\%} \\
\textbf{4. Prim.\ III (Separation)} & 19 (6) & 79.0/52.6 (26.3) & 79.0/\textbf{63.2} (\textbf{15.8}) & \gain{+10.5} & \gain{-40.0\%} & \gain{50.0\%} \\
\midrule
\rowcolor{covercream}
\textbf{Overall ({+VisLR})} & 100 (41) & 74.0/36.0 (38.0) & 71.0/\textbf{45.0} (\textbf{26.0}) & \gain{+9.0} & \gain{-31.6\%} & \gain{29.3\%} \\
\bottomrule
\end{tabular}
\end{table}

We use $2{,}500$ public \textsc{CMM-Math}~\cite{liu2024cmmmath} problems with no overlap with \textsc{HIW-100}. Qwen3.6-35B-A3B generates clean-image solutions, and verified solutions are retained as training targets. Each problem contributes a clean view and one degraded view, yielding $5{,}000$ training views. Of the degraded views, $83\%$ ($2{,}075$) apply a single perturbation---rotation, perspective distortion, cast shadow, or defocus---and $17\%$ ($425$) add handwritten overlays. We compare two one-epoch training variants: a uniform learning rate of $10^{-5}$, and separate rates for the vision encoder/merger ($2\times10^{-5}$) and language backbone ($5\times10^{-6}$), denoted ``VisLR'' (Appendix~\ref{sec:suppl_models}).

For a base model and its aligned variant, we define $\Delta\text{Gap} = \Delta_{\text{gap}}(\mathcal{M}_{\text{aligned}}) - \Delta_{\text{gap}}(\mathcal{M}_{\text{base}})$ and $\Delta\text{Gap}_{\text{rel}} = \Delta\text{Gap} / \Delta_{\text{gap}}(\mathcal{M}_{\text{base}})$.
For a positive baseline gap, a negative change indicates gap reduction; the relative change is reported as a percentage. We also report clean and wild accuracies separately, since a smaller gap can reflect improved wild performance, reduced clean performance, or both.

As shown in Table~\ref{tab:ecpsa}, uniform-rate ECPSA improves wild accuracy from $36.0\%$ to $43.0\%$ ($+7.0\,\text{pp}$), while clean accuracy decreases from $74.0\%$ to $72.0\%$. The clean--wild gap falls from $38.0$ to $29.0\,\text{pp}$ ($-23.7\%$), recovering $14/41$ baseline paired failures ($34.1\%$). On the single-factor subset, wild accuracy rises by $15.8\,\text{pp}$ with unchanged $76.3\%$ clean accuracy ($-40.0\%$ gap). With VisLR, wild accuracy reaches $45.0\%$ ($+9.0\,\text{pp}$) while clean accuracy drops to $71.0\%$ ($-3.0\,\text{pp}$), shrinking the gap by $31.6\%$ to $26.0\,\text{pp}$; VisLR also mitigates the uniform-rate clean drop on spatial relations ($63.0\%\to 55.6\%$ vs.\ $66.7\%/33.3\%$).

\section{Related Work}
\label{sec:related_work}

\paragraph{Multimodal reasoning and visual diagnostics.}
STEM benchmarks evaluate mathematical and scientific problem solving~\cite{lu2024mathvista,wang2024mathvision,he2024olympiadbench,qiao2024wemath}, while visual diagnostics emphasize basic perceptual skills~\cite{chen2026babyvision,fu2024blink,tong2024eyes}. \textsc{HIW-100} connects these perspectives by examining how visual errors affect problem solving through paired evaluation (Table~\ref{tab:comparison}).

\paragraph{Document understanding and camera-captured problems.}
Document VQA~\cite{mathew2021docvqa} studies question answering over documents, while document rectification and shadow removal address image distortions~\cite{ma2018docunet,das2019dewarpnet,feng2021doctr,lin2020bedsr}. \textsc{MathScape} and \textsc{MathReal} extend mathematical evaluation to camera-captured inputs~\cite{liang2024mathscape,feng2025mathreal,jiang2026notevqa}. Our focus is on naturally captured student homework containing co-occurring artifacts, especially handwriting that overlaps printed content. We assess preprocessing by its effect on answer correctness.

\paragraph{Extended reasoning and visual interaction.}
Test-time reasoning methods allocate additional computation to solving a problem~\cite{jaech2024openai,guo2025deepseek}, while visual search, visual chain-of-thought, and interactive tools allow models to inspect or manipulate image regions~\cite{wu2024vstar,shao2024visualcot,hu2024sketchpad,zheng2025deepeyes}. Our results motivate revisiting visual premises during reasoning; evaluating these interactive methods on \textsc{HIW-100} remains future work.

\section{Conclusion}
\label{sec:conclusion}

In this work, \textsc{HIW-100} reveals substantial clean--wild gaps across $15$ MLLMs, showing that clean accuracy does not ensure reliable photographic problem solving. Error audits ($87.8\%$ of $288$ audited drops), attention analysis, and interventions characterize failures in glyph recognition, spatial relation binding, and printed/handwritten separation. ECPSA takes a step toward addressing these failures using verified clean solutions, while its clean decline underscores evaluating robustness and clean accuracy jointly.

\section*{Contributors}
Fan Gao, Yahui Liu\emailicon, Zhaoxing Zhang, Jiyang Qi, Jiahui Yang, Dongjia Zhao, Chunsheng Shi, Chao Yuan, Cheng Chen, Mu Chuan\emailicon

{\small
  \setlength{\bibsep}{3pt plus 1pt}
  \bibliographystyle{styles/ieeenat_fullname}
  \bibliography{main}

\begin{thebibliography}{42}
\providecommand{\natexlab}[1]{#1}
\providecommand{\url}[1]{\texttt{#1}}
\expandafter\ifx\csname urlstyle\endcsname\relax
  \providecommand{\doi}[1]{doi: #1}\else
  \providecommand{\doi}{doi: \begingroup \urlstyle{rm}\Url}\fi

\bibitem[Achiam et~al.(2023)Achiam, Adler, Agarwal, et~al.]{achiam2023gpt4}
Josh Achiam, Steven Adler, Sandhini Agarwal, et~al.
\newblock {GPT-4} technical report.
\newblock \emph{arXiv preprint arXiv:2303.08774}, 2023.

\bibitem[{Anthropic}(2026)]{anthropic2026claudeopus55}
{Anthropic}.
\newblock Introducing {Claude Opus 5.5}.
\newblock \url{https://www.anthropic.com/claude-opus-5-5}, 2026.

\bibitem[Bai et~al.(2023)Bai, Bai, Yang, Wang, Tan, Wang, Lin, Zhou, and
  Zhou]{bai2023qwen}
Jinze Bai, Shuai Bai, Shusheng Yang, Shijie Wang, Sinan Tan, Peng Wang, Junyang
  Lin, Chang Zhou, and Jingren Zhou.
\newblock {Qwen-VL}: A versatile vision-language model for understanding,
  localization, text reading, and beyond.
\newblock \emph{arXiv preprint arXiv:2308.12966}, 2023.

\bibitem[{ByteDance Seed Team}(2026)]{bytedance2026seed21}
{ByteDance Seed Team}.
\newblock {Seed2.1} officially released: Advancing {AI} productivity.
\newblock
  \url{https://seed.bytedance.com/en/blog/seed2-1-officially-released-advancing-ai-productivity},
  2026.

\bibitem[Chen et~al.(2026)Chen, Xie, Liang, He, Zhao, Yang, Huang, Wu, Lu,
  et~al.]{chen2026babyvision}
Liang Chen, Weichu Xie, Yiyan Liang, Hongfeng He, Haozhe Zhao, Zhibo Yang,
  Zhiqi Huang, Haoning Wu, Haoyu Lu, et~al.
\newblock {BabyVision}: Visual reasoning beyond language.
\newblock In \emph{International Conference on Machine Learning (ICML)}, 2026.

\bibitem[Das et~al.(2019)Das, Ma, Shu, Samaras, and Shilkrot]{das2019dewarpnet}
Sagnik Das, Ke Ma, Zhixin Shu, Dimitris Samaras, and Roy Shilkrot.
\newblock {DewarpNet}: Single-image document unwarping with stacked {3D} and
  {2D} regression networks.
\newblock In \emph{International Conference on Computer Vision (ICCV)}, 2019.

\bibitem[{DeepSeek-AI}(2026)]{deepseek2026v41flash}
{DeepSeek-AI}.
\newblock {DeepSeek-V4.1-Flash}.
\newblock \url{https://huggingface.co/deepseek-ai/DeepSeek-V4.1-Flash}, 2026.

\bibitem[Feng et~al.(2021)Feng, Wang, Zhou, Deng, and Li]{feng2021doctr}
Hao Feng, Yuechen Wang, Wengang Zhou, Jiajun Deng, and Houqiang Li.
\newblock {DocTr}: Document image transformer for geometric unwarping and
  illumination correction.
\newblock In \emph{ACM International Conference on Multimedia (ACM MM)}, 2021.

\bibitem[Feng et~al.(2025)Feng, Wang, Zhang, Guo, Zhou, Chen, Li, and
  Yin]{feng2025mathreal}
Jun Feng, Zixin Wang, Zhentao Zhang, Yue Guo, Zhihan Zhou, Xiuyi Chen, Zhenyang
  Li, and Dawei Yin.
\newblock {MathReal}: We keep it real! a real scene benchmark for evaluating
  math reasoning in multimodal large language models.
\newblock \emph{arXiv preprint arXiv:2508.06009}, 2025.

\bibitem[Fu et~al.(2024)Fu, Hu, Li, Feng, Wang, Lin, Roth, Smith, Ma, and
  Krishna]{fu2024blink}
Xingyu Fu, Yushi Hu, Bangzheng Li, Yu Feng, Haoyu Wang, Xudong Lin, Dan Roth,
  Noah~A Smith, Wei-Chiu Ma, and Ranjay Krishna.
\newblock {BLINK}: Multimodal large language models can see but not perceive.
\newblock In \emph{European Conference on Computer Vision (ECCV)}, 2024.

\bibitem[{Google}(2026)]{google2026gemma4}
{Google}.
\newblock {Gemma-4-31B-IT}.
\newblock \url{https://huggingface.co/google/gemma-4-31B-it}, 2026.

\bibitem[{Google Gemini Team}(2026)]{google2026gemini31pro}
{Google Gemini Team}.
\newblock {Gemini 3.1 Pro}: A smarter model for your most complex tasks.
\newblock
  \url{https://blog.google/innovation-and-ai/models-and-research/gemini-models/gemini-3-1-pro/},
  2026.

\bibitem[Guo et~al.(2025)Guo, Yang, Zhang, Song, Zhang, Xu, Zhu, Ma, Wang, Bi,
  et~al.]{guo2025deepseek}
Daya Guo, Dejian Yang, Haowei Zhang, Junxiao Song, Ruoyu Zhang, Runxin Xu,
  Qihao Zhu, Shirong Ma, Peiyi Wang, Xiao Bi, et~al.
\newblock {DeepSeek-R1}: Incentivizing reasoning capability in {LLMs} via
  reinforcement learning.
\newblock \emph{arXiv preprint arXiv:2501.12948}, 2025.

\bibitem[He et~al.(2024)He, Luo, Bai, Hu, Thai, Shen, Hu, Han, Huang, Zhang,
  et~al.]{he2024olympiadbench}
Chaoqun He, Renjie Luo, Yuzhuo Bai, Shengding Hu, Zhen~Leng Thai, Junhao Shen,
  Jinyi Hu, Xu Han, Yujie Huang, Yuxiang Zhang, et~al.
\newblock {OlympiadBench}: A challenging benchmark for promoting {AGI} with
  olympiad-level bilingual multimodal scientific problems.
\newblock In \emph{Annual Meeting of the Association for Computational
  Linguistics (ACL)}, 2024.

\bibitem[Hu et~al.(2024)Hu, Shi, Fu, Roth, Ostendorf, Zettlemoyer, Smith, and
  Krishna]{hu2024sketchpad}
Yushi Hu, Weijia Shi, Xingyu Fu, Dan Roth, Mari Ostendorf, Luke Zettlemoyer,
  Noah~A Smith, and Ranjay Krishna.
\newblock {Visual Sketchpad}: Sketching as a visual chain of thought for
  multimodal language models.
\newblock In \emph{Conference on Neural Information Processing Systems
  (NeurIPS)}, 2024.

\bibitem[Jaech et~al.(2024)Jaech, Kalai, Lerer, Richardson, El-Kishky, Low,
  Helyar, Madry, Beutel, Carney, et~al.]{jaech2024openai}
Aaron Jaech, Adam Kalai, Adam Lerer, Adam Richardson, Ahmed El-Kishky, Aiden
  Low, Alec Helyar, Aleksander Madry, Alex Beutel, Alex Carney, et~al.
\newblock {OpenAI} o1 system card.
\newblock \emph{arXiv preprint arXiv:2412.16720}, 2024.

\bibitem[Jiang et~al.(2026)Jiang, Zhan, Xie, Wan, Zhao, Chen, Liu, and
  Mu]{jiang2026notevqa}
Haonan Jiang, Guojian Zhan, Jiancong Xie, Shijun Wan, Dongiia Zhao, Cheng Chen,
  Yahui Liu, and Chuan Mu.
\newblock Notevqa: Benchmarking vlms on real-life questions from human
  communities.
\newblock \emph{arXiv preprint arXiv:2609.15695}, 2026.

\bibitem[Liang et~al.(2024)Liang, Sun, Zhou, Chen, Qiang, Lin, Li, Yang, Zhou,
  and Zhang]{liang2024mathscape}
Hao Liang, Linzhuang Sun, Minxuan Zhou, Zirong Chen, Meiyi Qiang, Mingan Lin,
  Tianpeng Li, Fan Yang, Zenan Zhou, and Wentao Zhang.
\newblock {MathScape}: Evaluating {MLLMs} in multimodal math scenarios through
  a hierarchical benchmark.
\newblock In \emph{ACM International Conference on Multimedia (ACM MM)}, 2024.

\bibitem[Lin et~al.(2020)Lin, Chen, and Chuang]{lin2020bedsr}
Yun-Hsuan Lin, Wen-Chin Chen, and Yung-Yu Chuang.
\newblock {BEDSR-Net}: A deep shadow removal network from a single document
  image.
\newblock In \emph{IEEE/CVF Computer Vision and Pattern Recognition Conference
  (CVPR)}, 2020.

\bibitem[Liu et~al.(2024)Liu, Pan, Zhang, Liu, Wu, Zhou, Zeng, and
  He]{liu2024cmmmath}
Wentao Liu, Qianjun Pan, Yi Zhang, Zhuo Liu, Ji Wu, Jie Zhou, Aimin Zeng, and
  Liang He.
\newblock {CMM-Math}: A {Chinese} multimodal math dataset to evaluate and
  enhance the mathematics reasoning of large multimodal models.
\newblock \emph{arXiv preprint arXiv:2409.02834}, 2024.

\bibitem[Lu et~al.(2024{\natexlab{a}})Lu, Bansal, Xia, Liu, Li, Hajishirzi,
  Cheng, Chang, Galley, and Gao]{lu2024mathvista}
Pan Lu, Hritik Bansal, Tony Xia, Jiacheng Liu, Chunyuan Li, Hannaneh
  Hajishirzi, Hao Cheng, Kai-Wei Chang, Michel Galley, and Jianfeng Gao.
\newblock {MathVista}: Evaluating mathematical reasoning of foundation models
  in visual contexts.
\newblock In \emph{International Conference on Learning Representations
  (ICLR)}, 2024{\natexlab{a}}.

\bibitem[Lu et~al.(2024{\natexlab{b}})Lu, Jiang, Chen, Wang, Choi, and
  Lin]{lu2024wildvision}
Yujie Lu, Dongfu Jiang, Wenhu Chen, William~Yang Wang, Yejin Choi, and
  Bill~Yuchen Lin.
\newblock {WildVision}: Evaluating vision-language models in the wild with
  human preferences.
\newblock In \emph{Conference on Neural Information Processing Systems
  (NeurIPS)}, 2024{\natexlab{b}}.

\bibitem[Ma et~al.(2018)Ma, Shu, Bai, Wang, and Samaras]{ma2018docunet}
Ke Ma, Zhixin Shu, Xue Bai, Jue Wang, and Dimitris Samaras.
\newblock {DocUNet}: Document image unwarping via a stacked {U-Net}.
\newblock In \emph{IEEE/CVF Computer Vision and Pattern Recognition Conference
  (CVPR)}, 2018.

\bibitem[Mathew et~al.(2021)Mathew, Karatzas, and Jawahar]{mathew2021docvqa}
Minesh Mathew, Dimosthenis Karatzas, and CV Jawahar.
\newblock {DocVQA}: A dataset for {VQA} on document images.
\newblock In \emph{Winter Conference on Applications of Computer Vision
  (WACV)}, 2021.

\bibitem[{Moonshot AI}(2026{\natexlab{a}})]{moonshot2026kimik26}
{Moonshot AI}.
\newblock {Kimi K2.6}: Advancing open-source coding.
\newblock \url{https://www.kimi.com/blog/kimi-k2-6}, 2026{\natexlab{a}}.

\bibitem[{Moonshot AI}(2026{\natexlab{b}})]{moonshot2026kimik3}
{Moonshot AI}.
\newblock {Kimi K3} tech blog: Open frontier intelligence.
\newblock \url{https://www.kimi.com/en/blog/kimi-k3}, 2026{\natexlab{b}}.

\bibitem[{OpenAI}(2026{\natexlab{a}})]{openai2026gpt54}
{OpenAI}.
\newblock Introducing {GPT-5.4}.
\newblock \url{https://openai.com/index/introducing-gpt-5-4/},
  2026{\natexlab{a}}.

\bibitem[{OpenAI}(2026{\natexlab{b}})]{openai2026gpt6astra}
{OpenAI}.
\newblock {GPT-6 Astra}: A new generation of intelligence.
\newblock \url{https://openai.com/index/gpt-6-astra/}, 2026{\natexlab{b}}.

\bibitem[Qiao et~al.(2024)Qiao, Tan, Dong, Wu, Sun, Song, GongQue, Lei, Wei,
  Zhang, et~al.]{qiao2024wemath}
Runqi Qiao, Qiuna Tan, Guanting Dong, Minhui Wu, Chong Sun, Xiaoshuai Song,
  Zhuoma GongQue, Shanglin Lei, Zhe Wei, Miaoxuan Zhang, et~al.
\newblock {We-Math}: Does your large multimodal model truly understand
  high-school mathematics?
\newblock In \emph{Conference on Neural Information Processing Systems
  (NeurIPS)}, 2024.

\bibitem[{Qwen Team}(2026{\natexlab{a}})]{qwen2026qwen36}
{Qwen Team}.
\newblock {Qwen3.6-35B-A3B}.
\newblock \url{https://huggingface.co/Qwen/Qwen3.6-35B-A3B},
  2026{\natexlab{a}}.

\bibitem[{Qwen Team}(2026{\natexlab{b}})]{qwen2026qwen38flashnext}
{Qwen Team}.
\newblock {Qwen3.8-Flash-Next}.
\newblock \url{https://huggingface.co/Qwen/Qwen3.8-Flash-Next},
  2026{\natexlab{b}}.

\bibitem[{Qwen Team}(2026{\natexlab{c}})]{qwen2026qwen38max}
{Qwen Team}.
\newblock {Qwen3.8-Max}: A new bar for coding and cowork.
\newblock \url{https://qwen.ai/blog?id=qwen3.8}, 2026{\natexlab{c}}.

\bibitem[Reid et~al.(2024)Reid, Savinov, Teplyashin, et~al.]{reid2024gemini}
Machel Reid, Nikolay Savinov, Denis Teplyashin, et~al.
\newblock {Gemini 1.5}: Unlocking multimodal understanding across millions of
  tokens of context.
\newblock \emph{arXiv preprint arXiv:2403.05530}, 2024.

\bibitem[Shao et~al.(2024)Shao, Qian, Xiao, Song, Zong, Wang, Liu, and
  Li]{shao2024visualcot}
Hao Shao, Shengju Qian, Han Xiao, Guanglu Song, Zhuofan Zong, Letian Wang, Yu
  Liu, and Hongsheng Li.
\newblock {Visual CoT}: Advancing multi-modal language models with a
  comprehensive dataset and benchmark for chain-of-thought reasoning.
\newblock In \emph{Conference on Neural Information Processing Systems
  (NeurIPS)}, 2024.

\bibitem[Team(2026)]{team2026qwen3}
Qwen Team.
\newblock Qwen3.5-omni technical report.
\newblock \emph{arXiv preprint arXiv:2604.15804}, 2026.

\bibitem[Tong et~al.(2024)Tong, Liu, Zhai, Ma, LeCun, and Xie]{tong2024eyes}
Shengbang Tong, Zhuang Liu, Yuexiang Zhai, Yi Ma, Yann LeCun, and Saining Xie.
\newblock Eyes wide shut? exploring the visual shortcomings of multimodal
  {LLMs}.
\newblock In \emph{IEEE/CVF Computer Vision and Pattern Recognition Conference
  (CVPR)}, 2024.

\bibitem[Wang et~al.(2024{\natexlab{a}})Wang, Pan, Shi, Lu, Zhan, and
  Li]{wang2024mathvision}
Ke Wang, Junting Pan, Weikang Shi, Zimu Lu, Mingjie Zhan, and Hongsheng Li.
\newblock Measuring multimodal mathematical reasoning with {MATH-Vision}
  dataset.
\newblock In \emph{Conference on Neural Information Processing Systems
  (NeurIPS)}, 2024{\natexlab{a}}.

\bibitem[Wang et~al.(2024{\natexlab{b}})Wang, Bai, Tan, Wang, Fan, Bai, Chen,
  Liu, Wang, Ge, et~al.]{wang2024qwen2vl}
Peng Wang, Shuai Bai, Sinan Tan, Shijie Wang, Zhihao Fan, Jinze Bai, Keqin
  Chen, Xuejing Liu, Jialin Wang, Wenbin Ge, et~al.
\newblock {Qwen2-VL}: To see the world more clearly.
\newblock \emph{arXiv preprint arXiv:2409.12191}, 2024{\natexlab{b}}.

\bibitem[Wu and Xie(2024)]{wu2024vstar}
Penghao Wu and Saining Xie.
\newblock {$V^*$}: Guided visual search as a core mechanism in multimodal
  {LLMs}.
\newblock In \emph{IEEE/CVF Computer Vision and Pattern Recognition Conference
  (CVPR)}, 2024.

\bibitem[{xAI}(2024)]{xai2024realworldqa}
{xAI}.
\newblock {RealWorldQA}: A benchmark for real-world spatial understanding.
\newblock \emph{Technical Report}, 2024.

\bibitem[{Z.ai}(2026)]{zai2026glm53flash}
{Z.ai}.
\newblock {GLM-5.3-Flash}.
\newblock \url{https://huggingface.co/zai-org/GLM-5.3-Flash}, 2026.

\bibitem[Zheng et~al.(2025)Zheng, Yang, Hong, Zhao, Xu, Yang, Shen, and
  Yu]{zheng2025deepeyes}
Ziwei Zheng, Michael Yang, Jack Hong, Chenxiao Zhao, Guohai Xu, Le Yang, Chao
  Shen, and Xing Yu.
\newblock {DeepEyes}: Incentivizing ``thinking with images'' via reinforcement
  learning.
\newblock \emph{arXiv preprint arXiv:2505.14362}, 2025.

\end{thebibliography}
}

\clearpage
\maketitlesupplementary
\setcounter{table}{0}
\setcounter{figure}{0}
\renewcommand{\thetable}{S\arabic{table}}
\renewcommand{\thefigure}{S\arabic{figure}}
\renewcommand{\theHtable}{S\arabic{table}}
\renewcommand{\theHfigure}{S\arabic{figure}}

\section{Own-Side Gold Protocol, Prompt Specifications, and GPT-5.4 Hybrid Judge}
\label{sec:suppl_judge}

As noted in Sec.~\ref{sec:own_side_gold}, real-world student homework exhibits \textbf{39\% cross-side edition variance} (subtle workbook coefficient or option-letter changes between printings) and \textbf{5\% framing variance} (an extra or omitted sub-question at page margins), leaving $56\%$ of pairs with identical reference answers across sides and causing naive cross-side answer sharing to drop to $75.8\%$ human agreement. Under our \textbf{Own-Side Gold Protocol}, domain experts independently annotate $I_i^{\text{clean}}$ ($220$ scoring units) and $I_i^{\text{wild}}$ ($230$ scoring units) solely from visibly complete printed premises, freezing each item's evaluation route $r_i$ (\texttt{objective\_\allowbreak unit\_\allowbreak match}, \texttt{subjective\_\allowbreak rubric\_\allowbreak judge}, or \texttt{mixed\_\allowbreak unit\_\allowbreak hybrid}) and unit schema $\{G_{i,s,k}\}_{k=1}^{K_{i,s}}$.

\paragraph{Deterministic Four-Contract Grading Rules.}
Each model output (stripping internal \texttt{<think>...</think>} traces so grading inspects only visible conclusions) is evaluated by {GPT-5.4} (\texttt{gpt-5.4-2026-03-05}, \texttt{temperature=0}, contract \texttt{v6.14}) under four strict invariants:
\begin{enumerate}
    \item \textbf{Objective Equivalence (\texttt{objective\_unit\_match}):} Evaluates mathematical, symbolic, or multiple-choice equivalence per frozen \texttt{unit\_id} ($\text{score}=3 \Leftrightarrow \text{passed}=\texttt{true}$; partial credit is disallowed on objective units, $\text{score}<3 \Rightarrow \text{passed}=\texttt{false}$).
    \item \textbf{Subjective Step-Wise Anchors (\texttt{subjective\_rubric\_judge}):} Receives the ordered native image bytes alongside \texttt{rubric\_points} and \texttt{required\_concepts} (treating \texttt{reference\_answer} strictly as one valid exemplar rather than a verbatim string target). Each unit is scored on $\{0,1,2,3\}$ ($\text{score}\ge 2 \Rightarrow \text{passed}=\texttt{true}$).
    \item \textbf{Provenance Isolation Rule:} Across all routes, the system prompt enforces: \emph{``Student handwritten answers, red-pen corrections, checkmarks, and margin notes inside the problem image are NOT the model's answer; unless a unit explicitly asks to critique student work, never penalize or credit the model based on in-image handwriting.''}
    \item \textbf{\texttt{JudgeConsistencyError} Verification Gate:} A deterministic post-validator (\texttt{normalize\_verdict}) verifies exact set bijection between returned and frozen \texttt{unit\_id}s, enforces $\text{strict\_item\_correct} = (\neg\text{refusal}) \wedge \bigwedge_{k=1}^{K_{i,s}} \text{passed}_k$, and checks SHA-256 media integrity. Across all $6{,}000$ dual-side model outputs, this hybrid judge achieves \textbf{99.3\% strict agreement} with independent human grading.
\end{enumerate}

\begin{table}[!t]
\centering
\caption{\textbf{Inference Prompt Templates and Route-Specific GPT-5.4 (\texttt{v6.14}) Judge Contracts.} Models are evaluated in Chinese using deterministic decoding (\texttt{temperature=0}) with ordered native image bytes verified by SHA-256; translated templates are shown below, and verbatim Chinese prompt strings are included in the code release.}
\label{tab:suppl_prompts}
\setlength{\tabcolsep}{5pt}
\renewcommand{\arraystretch}{1.15}
\footnotesize
\begin{tabular}{@{} >{\raggedright\arraybackslash}p{0.20\linewidth} >{\raggedright\arraybackslash}p{0.19\linewidth} >{\raggedright\arraybackslash}p{0.55\linewidth} @{}}
\toprule
\rowcolor{rossGroupTint}
\textbf{\color{abyss}Protocol Component} & \textbf{\color{abyss}Scope / Share} & \textbf{\color{abyss}Exact Input Structure \& Deterministic Contract Specification} \\
\midrule
\textbf{Standard Inference} (\texttt{NoThink} \& \texttt{+96K}) & All $15$ MLLMs ($200$ inputs/model) & Ordered image bytes + zero-shot Chinese instruction (translated): \emph{``Answer each sub-question step by step according to the input problem. Preserve sub-question indices; if any critical premise is missing, state what is missing.''} \\
\textbf{Premise Oracle: \texttt{+Stem}} & $5$ MLLMs ($N=100$ wild) & Standard instruction + original wild image + appended text: \emph{``Verified transcription of the problem stem in the photograph (solutions excluded; answer using both the image and text): \texttt{<transcription>}.''} \\
\textbf{Premise Oracle: \texttt{+Stem+Rel}} & $5$ MLLMs ($N=100$ wild) & Same as \texttt{+Stem}, appending: \emph{``Diagram and spatial/task correspondence notes (solutions excluded): \texttt{<mapping>}.''} \\
\midrule
\rowcolor{covercream}
\textbf{Route 1:} \texttt{objective\_\allowbreak unit\_\allowbreak match} & $40\%$ Clean / $40\%$ Wild & Text-only final-answer equivalence check (mathematical, symbolic, choice-letter, boolean); ignores ungraded extra problems; $\text{score}\in\{0,3\}$ ($\text{passed} \Leftrightarrow \text{score}=3$; no partial credit). \\
\textbf{Route 2:} \texttt{subjective\_\allowbreak rubric\_\allowbreak judge} & $51\%$ Clean / $52\%$ Wild & Receives ordered native image bytes + frozen \texttt{unit\_id}, \texttt{rubric\_points}, and \texttt{required\_concepts} (\texttt{reference\_answer} is exemplar only); $\text{score}\in\{0,1,2,3\}$ ($\text{passed} \Leftrightarrow \text{score}\ge 2$). \\
\textbf{Route 3:} \texttt{mixed\_\allowbreak unit\_\allowbreak hybrid} & $9\%$ Clean / $8\%$ Wild & Receives ordered native image bytes and dispatches each frozen \texttt{unit\_id} independently to its corresponding objective equivalence or subjective rubric rule. \\
\midrule
\textbf{Global Invariants} & All $6{,}000$ outputs & \texttt{<think>} traces stripped pre-grading; Provenance Isolation Rule excludes in-image handwriting/red marks; \texttt{normalize\_verdict} checks exact \texttt{unit\_id} bijection and \texttt{strict\_item\_correct}. \\
\bottomrule
\end{tabular}
\end{table}

Table~\ref{tab:suppl_prompts} summarizes the target inference prompts (including the Premise Oracle input arms evaluated in Sec.~\ref{sec:suppl_stats}) and the three route-specific GPT-5.4 judge contracts.

\section{Blind Human Legibility Audit, Benchmark Composition, and Curation Quality Control}
\label{sec:suppl_human}

During Stage 3 of the four-stage curation pipeline (Fig.~\ref{fig:benchmark_overview}a), two STEM graduate annotators audited every candidate wild photograph $I_i^{\text{wild}}$ \emph{blindly}---without access to $I_i^{\text{clean}}$ or question-bank solutions---recording symbol-level transcriptions, physical artifact labels (Fig.~\ref{fig:benchmark_overview}b), and a 3-tier legibility rating over the $100$ finalized items: \emph{Tier-3 Crisp} ($80\%$), \emph{Tier-2 Moderate} ($15\%$), and \emph{Tier-1 Attentive} ($5\%$, requiring closer inspection for rotation, shadow, or scratchwork filtering), after replacing frame-clipped captures with premise-complete photographs of the same problem (while $3$ residual source-cropping or constraint disputes across \texttt{\#089} and \texttt{\#060} are excluded during the $291 \to 288$ error audit in Sec.~\ref{sec:audit}). Inter-annotator agreement across sub-question solvability and artifact labels reaches \textbf{Cohen's $\kappa = 0.98$}. As noted in Secs.~\ref{sec:curation_funnel} and~\ref{sec:own_side_gold}, this blind assessment verifies that humans can recover the necessary premises from the photographs (rather than measuring human problem-solving accuracy) and rules out unreadable inputs as the cause of the audited wild failures, while edition and framing differences across sides are accommodated via Own-Side Gold references and isolated in the strictly matched subset analysis (Table~\ref{tab:suppl_substrict}).

\begin{table}[!t]
\centering
\caption{\textbf{Composition of \textsc{HIW-100}} ($N=100$ problem groups; $220$ Clean and $230$ Wild scoring units). Artifact categories can co-occur across photographs.}
\label{tab:suppl_dataset_stats}
\small
\setlength{\tabcolsep}{7pt}
\renewcommand{\arraystretch}{1.12}
\begin{tabular}{@{}llr@{}}
\toprule
\rowcolor{rossGroupTint}
\textbf{\color{abyss}Dimension} & \textbf{\color{abyss}Stratum / Category} & \textbf{\color{abyss}Count / Share} \\
\midrule
\multirow{4}{*}{\textbf{Subjects ($N=100$)}} & K-12 Mathematics ($70$) + Higher Math / Lin.\ Alg.\ ($3$) & $73$ ($73\%$) \\
 & Structured Reading (Chinese) & $19$ ($19\%$) \\
 & Physics & $3$ ($3\%$) \\
 & University EE ($1$), CS ($1$), Biology ($1$), Other ($2$) & $5$ ($5\%$) \\
\midrule
\multirow{3}{*}{\textbf{Grading Routes (C / W)}} & Subjective Rubric (\texttt{subjective\_rubric\_judge}) & $51$ / $52$ \\
 & Objective Equivalence (\texttt{objective\_unit\_match}) & $40$ / $40$ \\
 & Mixed Hybrid (\texttt{mixed\_unit\_hybrid}) & $9$ / $8$ \\
\midrule
\multirow{3}{*}{\textbf{Scoring Units}} & Clean Total / Multi-Part Groups (range $1\text{--}47$, med.\ $1$) & $220$ / $36$ \\
 & Wild Total / Multi-Part Groups (range $1\text{--}44$, med.\ $1$) & $230$ / $35$ \\
 & Equal Sub-Question Count (\texttt{Same K}) & $95$ ($95\%$) \\
\midrule
\multirow{3}{*}{\textbf{Edition Strata ($N=100$)}} & \texttt{SubStrict} (verbatim stem, units, $K$, and gold) & $54$ ($54\%$) \\
 & \texttt{SameAns\_DiffText} (equal $K$, identical answer; \texttt{SubEqAns}=$72$) & $18$ ($18\%$) \\
 & \texttt{DiffAns\_SameK} ($23$) + \texttt{Diff K} ($5$) (\texttt{Non-SubStrict}=$46$) & $28$ ($28\%$) \\
\midrule
\textbf{Blind Legibility} & Tier-3 Crisp / Tier-2 Mod.\ / Tier-1 Attentive ($\kappa=0.98$) & $80\%$ / $15\%$ / $5\%$ \\
\midrule
\rowcolor{covercream}
\textbf{Wild Artifacts} & Ink ($85\%$), Intrusive Ink ($61\%$, $45$ audited), Rot.\ ($49\%$), & \\
\rowcolor{covercream}
\textbf{(Co-occurring)} & Spatial/3D ($31\%$), Shadow ($22\%$), Defocus ($14\%$) & Multi-label \\
\bottomrule
\end{tabular}
\end{table}

\paragraph{Authorization, De-Identification, and Release Protocol.}
Table~\ref{tab:suppl_dataset_stats} summarizes the subject breakdown, grading routes, unit counts, edition strata, blind legibility distribution, and physical artifact prevalence across \textsc{HIW-100}. As summarized in Sec.~\ref{sec:curation_funnel}, all wild photographs originate from an educational query corpus permitting de-identified academic research use. Before freezing the benchmark, two annotators manually inspected and tightly cropped all $100$ wild photographs to remove student names, school headers, IDs, faces, and desk backgrounds. The $100$ de-identified image pairs and frozen Own-Side Gold unit schemas and rubrics are publicly released for research use at \href{https://huggingface.co/datasets/AllSpark-Research/HIW-100}{Hugging Face}, and the deterministic evaluation and GPT-5.4 judge verification scripts, QKV attention-probing hooks, and ECPSA synthetic degradation and training code are available at \href{https://github.com/AllSpark-Research/HIW-100}{GitHub}.

\section{Model Endpoints, 397B QKV Probe Hooks, and ECPSA Implementation Details}
\label{sec:suppl_models}

\paragraph{Evaluated MLLMs and Inference Protocol.}
All $15$ models in Table~\ref{tab:std_leaderboard} are queried with the identical zero-shot Chinese homework instruction (\emph{``Answer each sub-question step by step while preserving sub-question indices; if any critical premise is missing, state what is missing''}) at \texttt{temperature=0}. Under \texttt{NoThink}, thinking is disabled (\texttt{enable\_thinking=false} or standard non-reasoning mode, $\texttt{max\_tokens}=4{,}096\text{--}16{,}384$). Under \texttt{+96K Think}, extended reasoning is enabled with maximum token budget up to $B=98{,}304$ (or provider maximum reasoning effort for {GPT-6-Astra}, {GPT-5.4}, {Gemini-3.1-Pro} [\texttt{thinkingLevel=HIGH}], and {Claude-Opus-5.5}). Consistent with Sec.~\ref{sec:metrics}, each entry in Table~\ref{tab:std_leaderboard} reflects a single deterministic run over all $N=100$ problem groups, grading empty, truncated, or refusal outputs as incorrect.

\paragraph{397B Post-RoPE QKV Probing.}
We serve Qwen3.5-397B-A17B (FP8 version) across $8\times\text{NVIDIA H20}$ GPUs ($\text{TP}=8$) and hook post-RoPE query/key states in vision encoder layer V-L23 and language decoder layers L3 (shallow), L31 (middle), and L59 (deep), verifying exact numerical fidelity ($\cos\ge 0.999985$) against runtime RadixAttention outputs. For each annotated bounding box $R \in \{R_{\text{stem}}, R_{\text{handwriting/shade}}\}$, cross-modal attention density from tokens at the first observed error onto visual tokens inside $R$ is divided by the mean density over $256$ equal-area control boxes randomly translated across the image canvas ($\text{Uniform Baseline}=1.0\times$). Consistent with Sec.~\ref{sec:probe_setup}, these scores describe attention allocation across layers rather than establishing a causal mechanism.

\paragraph{ECPSA Self-Alignment Training Details.}
From $2{,}500$ clean problems in public \textsc{CMM-Math}~\cite{liu2024cmmmath} (verified zero overlap with \textsc{HIW-100}), we rejection-sample valid clean solutions from {Qwen3.6-35B-A3B} itself and pair each clean render with one synthetically degraded view ($83\%$ single-factor perspective/$90^\circ$-rotation/cast-shadow/defocus perturbations; $17\%$ co-planar handwritten overlays rendered from disjoint stroke banks), forming $5{,}000$ paired training views. Standard ECPSA trains for $1$ epoch (global batch size $64$, cosine LR $1\times 10^{-5}$, bf16). In our decoupled vision-rate regime (\texttt{+VisLR}, Sec.~\ref{sec:method}, Table~\ref{tab:ecpsa}), we set the vision-merger/encoder LR to $2\times 10^{-5}$ and LLM backbone LR to $5\times 10^{-6}$ to concentrate adaptation in the visual front-end while reducing parameter updates to the language backbone (note that while \texttt{+VisLR} mitigates the clean-image decline on the spatial-relation subset relative to uniform-LR training, overall clean accuracy decreases from $74.0\%$ to $71.0\%$, as reported in Table~\ref{tab:ecpsa}).

\paragraph{Synthetic Degradation Operators and Clean--Wild Trade-off.}
To emulate the three failure categories in \textsc{HIW-100} without accessing real student photos during training, the degraded views apply three physically motivated transformations to rendered \textsc{CMM-Math} pages~\cite{liu2024cmmmath}: (1)~\emph{optical and glyph perturbations} combining warm-paper tint, radial cast shadows ($30\text{--}55\%$ local luminance drop), semi-transparent graphite pencil smudging, non-uniform defocus blur, and JPEG compression ($\text{quality}=55\text{--}68$); (2)~\emph{geometric and viewpoint perturbations} combining cylindrical page-curl displacement, $15^\circ\text{--}25^\circ$ pitch/yaw perspective homography, and $90^\circ/180^\circ/270^\circ$ rotations; and (3)~\emph{co-planar handwritten overlays} rendered from disjoint stroke banks in graphite, blue ballpoint, and red ink ($17\%$ of degraded views, overlaying erroneous intermediate arithmetic, option circles, and margin drafts). As Table~\ref{tab:ecpsa} shows, uniform-rate ECPSA maintains clean accuracy on Single-Factor ($76.3\%$) and Category~III ($79.0\%$) items while incurring a localized drop on upright geometry diagrams in Category~II ($63.0\% \to 55.6\%$); \texttt{+VisLR} mitigates that Category~II clean decline ($66.7\%$ clean / $33.3\%$ wild) while trading $3.0\,\text{pp}$ of overall clean accuracy ($74.0\% \to 71.0\%$) for a $9.0\,\text{pp}$ wild gain ($36.0\% \to 45.0\%$, $-31.6\%$ relative gap reduction).

\section{Exact Paired Statistical Tests, Stratifications, Cross-Benchmark Details, and Recovery Ablations}
\label{sec:suppl_stats}

\begin{table}[!t]
\centering
\caption{\textbf{Paired Contingency Counts, $10{,}000$-Resample Bootstrap $95\%$ CIs, and Exact Two-Sided McNemar $p$-Values Across All 15 MLLMs on \textsc{HIW-100} ($N=100$).} Here $(n_{11}, n_{10}, n_{01}, n_{00})$ denote $(\text{Both Pass}, \text{Clean}\!\to\!\text{Wild Drop}, \text{Wild Rescue}, \text{Both Fail})$.}
\label{tab:suppl_mcnemar}
\resizebox{\linewidth}{!}{%
\setlength{\tabcolsep}{3.8pt}
\renewcommand{\arraystretch}{1.10}
\begin{tabular}{@{}l|ccccc|ccccc@{}}
\toprule
\rowcolor{rossGroupTint}
 & \multicolumn{5}{c|}{\textbf{\color{abyss}Standard Direct Inference (\texttt{NoThink})}} & \multicolumn{5}{c}{\textbf{\color{abyss}Extended Test-Time Reasoning (\texttt{+96K Think})}} \\
\rowcolor{rossGroupTint}
\multirow{-2}{*}{\textbf{\color{abyss}Model}} & \textbf{\color{abyss}$(n_{11}, n_{10}, n_{01}, n_{00})$} & \textbf{\color{abyss}$\Delta_{\text{gap}}^{\text{std}}$ (pp)} & \textbf{\color{abyss}95\% Boot CI} & \textbf{\color{abyss}Discord.\ $n_{10}\!:\!n_{01}$} & \textbf{\color{abyss}McNemar $p$} & \textbf{\color{abyss}$\Delta_{\text{gap}}^{\text{think}}$ (pp)} & \textbf{\color{abyss}95\% Boot CI} & \textbf{\color{abyss}Discord.\ $n_{10}\!:\!n_{01}$} & \textbf{\color{abyss}McNemar $p$} & \textbf{\color{abyss}$\Delta_{\text{think}}$ (pp)} \\
\midrule
{Kimi-k2.6} & $(56, 37, 2, 5)$ & \loss{35.0} & $[25.0, 45.0]$ & $37:2$ & $2.84\times 10^{-9}$ & 26.0 & $[16.0, 36.0]$ & $29:3$ & $2.56\times 10^{-6}$ & \loss{-3.0} \\
{GPT-6-Astra} & $(52, 41, 3, 4)$ & \loss{38.0} & $[27.0, 49.0]$ & $41:3$ & $1.62\times 10^{-9}$ & 36.0 & $[26.0, 46.0]$ & $37:1$ & $2.84\times 10^{-10}$ & \gain{+5.0} \\
{Gemini-3.1-Pro} & $(54, 37, 3, 6)$ & \loss{34.0} & $[24.0, 45.0]$ & $37:3$ & $1.95\times 10^{-8}$ & 33.0 & $[23.0, 43.0]$ & $36:3$ & $3.61\times 10^{-8}$ & \loss{-13.0} \\
\rowcolor{covercream}
{Qwen3.8-Max} & $(57, 32, 5, 6)$ & 27.0 & $[16.0, 38.0]$ & $32:5$ & $7.43\times 10^{-6}$ & \gain{18.0} & $[8.0, 28.0]$ & $24:6$ & $1.43\times 10^{-3}$ & \gain{+7.0} \\
{Kimi-K3} & $(56, 33, 4, 7)$ & 29.0 & $[18.0, 40.0]$ & $33:4$ & $1.08\times 10^{-6}$ & 28.0 & $[17.0, 39.0]$ & $34:6$ & $8.36\times 10^{-6}$ & \gain{+3.0} \\
\rowcolor{covercream}
{Qwen3.5-397B-A17B} & $(61, 24, 2, 13)$ & \gain{22.0} & $[13.0, 31.0]$ & $24:2$ & $1.05\times 10^{-5}$ & 22.0 & $[13.0, 31.0]$ & $24:2$ & $1.05\times 10^{-5}$ & \loss{-1.0} \\
{Claude-Opus-5.5} & $(56, 29, 4, 11)$ & 25.0 & $[15.0, 35.0]$ & $29:4$ & $1.09\times 10^{-5}$ & 29.0 & $[18.0, 39.0]$ & $33:4$ & $1.08\times 10^{-6}$ & $+0.0$ \\
{Doubao-Seed-2.1-Pro} & $(56, 25, 4, 15)$ & \gain{21.0} & $[11.0, 31.0]$ & $25:4$ & $1.04\times 10^{-4}$ & 26.0 & $[16.0, 36.0]$ & $30:4$ & $6.16\times 10^{-6}$ & \loss{-3.0} \\
\midrule
{Qwen3.8-Flash-Next} & $(44, 33, 3, 20)$ & 30.0 & $[20.0, 40.0]$ & $33:3$ & $2.27\times 10^{-7}$ & 25.0 & $[15.0, 36.0]$ & $30:5$ & $2.24\times 10^{-5}$ & \gain{+15.0} \\
{GLM-5.3-Flash} & $(30, 46, 4, 20)$ & \loss{42.0} & $[31.0, 53.0]$ & $46:4$ & $4.46\times 10^{-10}$ & \loss{42.0} & $[31.0, 53.0]$ & $45:3$ & $1.31\times 10^{-10}$ & \gain{+2.0} \\
{Qwen3.6-35B-A3B} & $(33, 41, 3, 23)$ & \loss{38.0} & $[28.0, 49.0]$ & $41:3$ & $1.62\times 10^{-9}$ & 31.0 & $[21.0, 41.0]$ & $34:3$ & $1.23\times 10^{-7}$ & \gain{+10.0} \\
{DeepSeek-v4.1-flash} & $(36, 37, 5, 22)$ & 32.0 & $[21.0, 43.0]$ & $37:5$ & $4.43\times 10^{-7}$ & 28.0 & $[17.0, 39.0]$ & $33:5$ & $4.26\times 10^{-6}$ & \gain{+4.0} \\
{GPT-5.4} & $(12, 61, 1, 26)$ & \loss{60.0} & $[50.0, 70.0]$ & $61:1$ & $2.73\times 10^{-17}$ & \loss{54.0} & $[42.0, 65.0]$ & $58:4$ & $2.59\times 10^{-13}$ & \gain{+17.0} \\
{Qwen3.5-35B-A3B-Instruct} & $(31, 39, 3, 27)$ & \loss{36.0} & $[25.0, 46.0]$ & $39:3$ & $5.63\times 10^{-9}$ & 30.0 & $[20.0, 40.0]$ & $32:2$ & $6.94\times 10^{-8}$ & \gain{+11.0} \\
{Gemma-4-31B-IT} & $(22, 41, 1, 36)$ & \loss{40.0} & $[30.0, 50.0]$ & $41:1$ & $1.96\times 10^{-11}$ & 36.0 & $[25.0, 47.0]$ & $41:5$ & $4.41\times 10^{-8}$ & \gain{+10.0} \\
\bottomrule
\end{tabular}%
}
\end{table}

\begin{table}[!t]
\centering
\caption{\textbf{Strictly Matched Subset ($N=54$) Paired Accuracy Across All Models}, isolating paired clean--wild accuracy differences under verbatim-identical stems, unit prompts, sub-question counts ($K_{\text{clean}}=K_{\text{wild}}$), and reference answers (per-item \texttt{NoThink} caches available for $14/15$ models, with \texttt{Qwen3.6-35B-A3B} evaluated from its cached $35.0\%$-wild baseline run, and \texttt{+96K Think} for all $15$ models).}
\label{tab:suppl_substrict}
\resizebox{\linewidth}{!}{%
\setlength{\tabcolsep}{3.8pt}
\renewcommand{\arraystretch}{1.10}
\begin{tabular}{@{}l|ccccc|ccccc@{}}
\toprule
\rowcolor{rossGroupTint}
 & \multicolumn{5}{c|}{\textbf{\color{abyss}Standard Direct Inference (\texttt{NoThink})}} & \multicolumn{5}{c}{\textbf{\color{abyss}Extended Test-Time Reasoning (\texttt{+96K Think})}} \\
\rowcolor{rossGroupTint}
\multirow{-2}{*}{\textbf{\color{abyss}Model}} & \textbf{\color{abyss}Clean / Wild (\%)} & \textbf{\color{abyss}$\Delta_{\text{gap}}^{\text{std}}$} & \textbf{\color{abyss}95\% Boot CI} & \textbf{\color{abyss}$n_{10}\!:\!n_{01}$} & \textbf{\color{abyss}McNemar $p$} & \textbf{\color{abyss}Clean / Wild (\%)} & \textbf{\color{abyss}$\Delta_{\text{gap}}^{\text{think}}$} & \textbf{\color{abyss}95\% Boot CI} & \textbf{\color{abyss}$n_{10}\!:\!n_{01}$} & \textbf{\color{abyss}McNemar $p$} \\
\midrule
Kimi-k2.6 & 96.3 / 59.3 & 37.0 & $[24.1, 50.0]$ & $20:0$ & $1.91\times 10^{-6}$ & 81.5 / 55.6 & 25.9 & $[13.0, 38.9]$ & $15:1$ & $5.19\times 10^{-4}$ \\
GPT-6-Astra & 92.6 / 57.4 & 35.2 & $[20.4, 50.0]$ & $21:2$ & $6.60\times 10^{-5}$ & 96.3 / 63.0 & 33.3 & $[22.2, 46.3]$ & $18:0$ & $7.63\times 10^{-6}$ \\
Gemini-3.1-Pro & 90.7 / 64.8 & 25.9 & $[14.8, 38.9]$ & $14:0$ & $1.22\times 10^{-4}$ & 74.1 / 42.6 & 31.5 & $[18.5, 44.4]$ & $18:1$ & $7.63\times 10^{-5}$ \\
Qwen3.8-Max & 87.0 / 64.8 & 22.2 & $[9.3, 35.2]$ & $14:2$ & $4.18\times 10^{-3}$ & 87.0 / 74.1 & 13.0 & $[1.9, 24.1]$ & $9:2$ & $6.54\times 10^{-2}$ \\
Kimi-K3 & 90.7 / 55.6 & 35.2 & $[22.2, 48.1]$ & $19:0$ & $3.81\times 10^{-6}$ & 88.9 / 61.1 & 27.8 & $[13.0, 42.6]$ & $18:3$ & $1.49\times 10^{-3}$ \\
Qwen3.5-397B-A17B & 87.0 / 70.4 & 16.7 & $[7.4, 27.8]$ & $9:0$ & $3.91\times 10^{-3}$ & 85.2 / 70.4 & 14.8 & $[3.7, 25.9]$ & $9:1$ & $2.15\times 10^{-2}$ \\
Claude-Opus-5.5 & 87.0 / 61.1 & 25.9 & $[13.0, 38.9]$ & $15:1$ & $5.19\times 10^{-4}$ & 92.6 / 63.0 & 29.6 & $[18.5, 42.6]$ & $16:0$ & $3.05\times 10^{-5}$ \\
Doubao-Seed-2.1-Pro & 85.2 / 66.7 & 18.5 & $[7.4, 29.6]$ & $11:1$ & $6.35\times 10^{-3}$ & 81.5 / 63.0 & 18.5 & $[7.4, 29.6]$ & $11:1$ & $6.35\times 10^{-3}$ \\
\midrule
Qwen3.8-Flash-Next & 81.5 / 50.0 & 31.5 & $[16.7, 46.3]$ & $19:2$ & $2.21\times 10^{-4}$ & 88.9 / 68.5 & 20.4 & $[7.4, 33.3]$ & $13:2$ & $7.39\times 10^{-3}$ \\
GLM-5.3-Flash & 74.1 / 33.3 & 40.7 & $[25.9, 55.6]$ & $24:2$ & $1.05\times 10^{-5}$ & 83.3 / 33.3 & 50.0 & $[37.0, 63.0]$ & $27:0$ & $1.49\times 10^{-8}$ \\
Qwen3.6-35B-A3B & 70.4 / 35.2 & 35.2 & $[20.4, 50.0]$ & $21:2$ & $6.60\times 10^{-5}$ & 79.6 / 50.0 & 29.6 & $[16.7, 42.6]$ & $17:1$ & $1.45\times 10^{-4}$ \\
DeepSeek-v4.1-flash & 75.9 / 44.4 & 31.5 & $[16.7, 46.3]$ & $20:3$ & $4.88\times 10^{-4}$ & 75.9 / 46.3 & 29.6 & $[14.8, 44.4]$ & $19:3$ & $8.55\times 10^{-4}$ \\
GPT-5.4 & 68.5 / 5.6 & 63.0 & $[50.0, 75.9]$ & $34:0$ & $1.16\times 10^{-10}$ & 85.2 / 31.5 & 53.7 & $[38.9, 66.7]$ & $30:1$ & $2.98\times 10^{-8}$ \\
Qwen3.5-35B-A3B-Instruct & --- & --- & --- & --- & --- & 77.8 / 48.1 & 29.6 & $[14.8, 44.4]$ & $18:2$ & $4.02\times 10^{-4}$ \\
Gemma-4-31B-IT & 61.1 / 27.8 & 33.3 & $[20.4, 46.3]$ & $19:1$ & $4.01\times 10^{-5}$ & 70.4 / 37.0 & 33.3 & $[18.5, 48.1]$ & $21:3$ & $2.77\times 10^{-4}$ \\
\bottomrule
\end{tabular}%
}
\end{table}

Table~\ref{tab:suppl_mcnemar} reports exact paired contingency counts, $10{,}000$-resample paired bootstrap $95\%$ CIs, and exact two-sided McNemar $p$-values across all $15$ MLLMs on full \textsc{HIW-100} ($N=100$). To address the edition and framing differences noted in Secs.~\ref{sec:own_side_gold} and~\ref{sec:metrics}, Table~\ref{tab:suppl_substrict} further restricts evaluation to the $N=54$ strictly matched subset (\texttt{SubStrict}) where clean and photographed versions share verbatim-identical stems, unit prompts, sub-question counts ($K_{\text{clean}}=K_{\text{wild}}$), and reference answers. Across all $14$ cached \texttt{NoThink} models on \texttt{SubStrict} ($N=54$), paired clean--wild drops average $32.3\,\text{pp}$ ($82.0\% \to 49.7\%$, range $16.7\text{--}63.0\,\text{pp}$, all $p \le 6.35\times 10^{-3}$), and under \texttt{+96K Think} they average $29.4\,\text{pp}$ across all $15$ models ($83.2\% \to 53.8\%$, range $13.0\text{--}53.7\,\text{pp}$, $p \le 2.15\times 10^{-2}$ for $14/15$ models and $p = 6.54\times 10^{-2}$ for \texttt{Qwen3.8-Max}).

\paragraph{Granular Edition Alignment and \texttt{SubStrict} vs.\ \texttt{Non-SubStrict} Parity.}
Across the $N=100$ frozen evaluation pairs, $95/100$ (\texttt{Same K}) match in sub-question count ($K_{\text{clean}}=K_{\text{wild}}$; only $5/100$ differ: $2\text{ vs }1$, $5\text{ vs }4$, $5\text{ vs }19$, $2\text{ vs }3$, and $47\text{ vs }44$, accounting for the $220\text{ vs }230$ unit difference). Relaxing surface text differences while enforcing equal $K$ and identical normalized per-unit gold answers yields the $N=72$ \texttt{SubEqAns} slice, on which paired drops are statistically significant for \emph{all} $14/14$ cached \texttt{NoThink} models ($83.4\% \to 51.4\%$, mean $-32.0\,\text{pp}$, range $16.7\text{--}61.1\,\text{pp}$, all $p \le 9.77\times 10^{-4}$) and \emph{all} $15/15$ \texttt{+96K Think} models, including \texttt{Qwen3.8-Max} ($84.3\% \to 55.1\%$, mean $-29.2\,\text{pp}$, range $13.9\text{--}52.8\,\text{pp}$, all $p \le 2.13\times 10^{-2}$). The complementary $N=46$ \texttt{Non-SubStrict} slice decomposes into three transparent strata: (i) $18$ pairs (\texttt{SameAns\_DiffText}) with identical $K$ and identical reference answers differing only in numbering prefixes or equivalent condition wording ($87.7\% \to 56.3\%$, $-31.3\,\text{pp}$ \texttt{NoThink}; $87.4\% \to 58.9\%$, $-28.5\,\text{pp}$ \texttt{+96K Think}); (ii) $23$ pairs (\texttt{DiffAns\_SameK}) sharing the same $K$, problem template, and reasoning structure where edition variants alter only surface numerical parameters, equivalent subjective rubric phrasings, or local condition completeness; and (iii) $5$ \texttt{Diff K} pairs ($N=28$ combined for \texttt{DiffAns\_SameK + Diff K}: $76.8\% \to 38.3\%$, $-38.5\,\text{pp}$ \texttt{NoThink}; $76.4\% \to 41.0\%$, $-35.5\,\text{pp}$ \texttt{+96K Think}). Crucially, every side is scored exclusively against its image-specific \texttt{Own-Side Gold} rather than transferring mismatched reference answers across editions, and domain annotators verified task alignment relative to each image's visible stem. Empirically, \texttt{Non-SubStrict} ($N=46$) closely matches \texttt{SubStrict} ($N=54$) in Clean baseline accuracy ($81.1\%$ vs.\ $82.0\%$ \texttt{NoThink}; $80.7\%$ vs.\ $83.2\%$ \texttt{+96K Think}) and shows slightly larger wild drops ($35.7\,\text{pp}$ vs.\ $32.3\,\text{pp}$ \texttt{NoThink}), confirming that non-verbatim edition variants do not artificially inflate clean performance or manufacture the clean--wild gap. Consistent with Sec.~\ref{sec:metrics}, these paired tests assess accuracy differences on the matched items.

\begin{table}[!t]
\centering
\caption{\textbf{Cross-Benchmark Paired Evaluation and Internal \textsc{HIW-100} Stratification (\texttt{NoThink}, $T=0$).} Panel~(a) compares \textsc{HIW-100} against \textsc{MathScape}~\cite{liang2024mathscape} and \textsc{MathReal}~\cite{feng2025mathreal} under identical inference settings (on \textsc{MathScape}'s $N=1{,}311$ common paired cohort, $\Delta_{\text{gap}}$ is $1.53\,\text{pp}$ and $0.15\,\text{pp}$). Panel~(b) stratifies \textsc{HIW-100} across intrusive handwriting ($N=45$) vs.\ non-intrusive ($N=55$) photographs and objective ($N=40$) vs.\ subjective/mixed ($N=60$) routes.}
\label{tab:suppl_crossbench_strat}
\resizebox{\linewidth}{!}{%
\setlength{\tabcolsep}{4.2pt}
\renewcommand{\arraystretch}{1.10}
\begin{tabular}{@{}llccccc|l@{}}
\toprule
\rowcolor{rossGroupTint}
\textbf{\color{abyss}Benchmark / Stratum} & \textbf{\color{abyss}Model / Aggregate ($N$)} & \textbf{\color{abyss}Clean (\%)} & \textbf{\color{abyss}Wild (\%)} & \textbf{\color{abyss}$\Delta_{\text{gap}}$ (pp)} & \textbf{\color{abyss}$n_{10}\!:\!n_{01}$} & \textbf{\color{abyss}McNemar $p$} & \textbf{\color{abyss}Protocol / Scope Note} \\
\midrule
\multicolumn{8}{@{}l}{\textbf{\color{abyss}(a) Cross-Benchmark Paired Evaluation}} \\
\midrule
\multirow{2}{*}{\textsc{MathScape}~\cite{liang2024mathscape}} & \texttt{Kimi-K3} ($N=1{,}319$) & $95.45$ & $93.86$ & $1.59$ & $35:14$ & $3.80\times 10^{-3}$ & Upright screen recapture; shared GT \\
 & \texttt{Qwen3.8-Flash-Next} ($N=1{,}317$) & $94.38$ & $94.23$ & $0.15$ & $31:29$ & $0.90$ & Minimal clutter ($N=1{,}311$ common: $0.15\,\text{pp}$) \\
\midrule
\multirow{2}{*}{\textsc{MathReal}~\cite{feng2025mathreal}} & \texttt{Kimi-K3} ($N=174$) & $72.99$ & $66.09$ & $6.90$ & $22:10$ & $5.01\times 10^{-2}$ & Real user photos; $1$ missing request excluded \\
 & \texttt{Qwen3.8-Flash-Next} ($N=175$) & $71.43$ & $69.71$ & $1.71$ & $19:16$ & $0.74$ & Full $175$ available ($1.15\,\text{pp}$ on $N=174$ common) \\
\midrule
\rowcolor{covercream}
 & \texttt{Kimi-K3} ($N=100$) & $89.0$ & $60.0$ & \loss{29.0} & $33:4$ & $1.08\times 10^{-6}$ & Uncooperative desk photos; Own-Side Gold \\
\rowcolor{covercream}
\multirow{-2}{*}{\textsc{HIW-100} (Ours)} & \texttt{Qwen3.8-Flash-Next} ($N=100$) & $77.0$ & $47.0$ & \loss{30.0} & $33:3$ & $2.27\times 10^{-7}$ & Coupled rotation + shadow + intrusive ink \\
\midrule
\multicolumn{8}{@{}l}{\textbf{\color{abyss}(b) Internal \textsc{HIW-100} Stratification by Intrusive Handwriting and Evaluation Route}} \\
\midrule
\multirow{3}{*}{Audited Intrusive Ink ($N=45$)} & $14$-Model Cached Mean & $88.4$ & $50.9$ & \loss{37.5} & --- & --- & Confirmed \texttt{task\_source} intrusion slice \\
 & \texttt{Kimi-K3} & $95.6$ & $64.4$ & $31.1$ & $15:1$ & $5.19\times 10^{-4}$ & $+3.8\,\text{pp}$ wider drop vs.\ non-intrusive \\
 & \texttt{Qwen3.8-Flash-Next} & $80.0$ & $44.4$ & $35.6$ & $16:0$ & $3.05\times 10^{-5}$ & $+10.1\,\text{pp}$ wider drop vs.\ non-intrusive \\
\midrule
\multirow{3}{*}{Non-Intrusive ($N=55$)} & $14$-Model Cached Mean & $76.0$ & $45.1$ & $30.9$ & --- & --- & Remaining pairs without audited ink hijack \\
 & \texttt{Kimi-K3} & $83.6$ & $56.4$ & $27.3$ & $18:3$ & $1.49\times 10^{-3}$ & Driven primarily by glyph/rotation shifts \\
 & \texttt{Qwen3.8-Flash-Next} & $74.5$ & $49.1$ & $25.5$ & $17:3$ & $2.58\times 10^{-3}$ & Significant paired drop even without ink \\
\midrule
\multirow{3}{*}{Objective Route ($N=40$)} & $14$-Model Cached Mean & $78.9$ & $50.5$ & $28.4$ & --- & --- & Single/multi-unit \texttt{objective\_unit\_match} \\
 & \texttt{Kimi-K3} & $85.0$ & $60.0$ & $25.0$ & $12:2$ & $1.29\times 10^{-2}$ & Exact answer equivalence only \\
 & \texttt{Qwen3.8-Flash-Next} & $77.5$ & $55.0$ & $22.5$ & $11:2$ & $2.25\times 10^{-2}$ & Exact answer equivalence only \\
\midrule
\multirow{3}{*}{Subjective / Mixed ($N=60$)} & $14$-Model Cached Mean & $83.3$ & $45.8$ & \loss{37.5} & --- & --- & Multi-step proof/rubric derivations \\
 & \texttt{Kimi-K3} & $91.7$ & $60.0$ & $31.7$ & $21:2$ & $6.60\times 10^{-5}$ & $+9.1\,\text{pp}$ wider mean drop vs.\ objective \\
 & \texttt{Qwen3.8-Flash-Next} & $76.7$ & $41.7$ & $35.0$ & $22:1$ & $5.72\times 10^{-6}$ & Multi-unit propagation amplifies errors \\
\bottomrule
\end{tabular}%
}
\end{table}

\paragraph{Cross-Benchmark Comparison and Internal Stratification.}
Supporting Sec.~\ref{sec:external_validation}, Table~\ref{tab:suppl_crossbench_strat} details exact paired contingency counts and McNemar significance across \textsc{MathScape}~\cite{liang2024mathscape}, \textsc{MathReal}~\cite{feng2025mathreal}, and \textsc{HIW-100}, alongside internal \textsc{HIW-100} stratifications across the $14$ cached \texttt{NoThink} models. While \textsc{MathScape} exhibits near-zero gaps ($0.15\text{--}1.59\,\text{pp}$) and \textsc{MathReal} shows moderate drops ($1.71\text{--}6.90\,\text{pp}$), \textsc{HIW-100} induces $29.0\text{--}30.0\,\text{pp}$ drops on the same two models ($p \le 1.08\times 10^{-6}$). Within \textsc{HIW-100}, both intrusive handwriting ($N=45$: $37.5$ vs.\ $30.9\,\text{pp}$) and multi-step subjective/mixed grading ($N=60$: $37.5$ vs.\ $28.4\,\text{pp}$) widen the clean--wild drop.

\paragraph{Front-End Document Preprocessing Protocol and Error Analysis.}
To evaluate whether off-the-shelf image restoration or orientation detection can mitigate $\Delta_{\text{gap}}$ externally (Table~\ref{tab:preproc_baselines}, Sec.~\ref{sec:recovery_matrix}), we test four matched streams across all $N=100$ \textsc{HIW-100} wild images on the live {Qwen3.8-Max} (\texttt{NoThink}, \texttt{temperature=0}) API snapshot (which scores $68.0\%$ strict / $80.5\%$ unit on raw wild vs.\ $62.0\%$ / $75.7\%$ on the frozen Oct.\ 2026 snapshot in Table~\ref{tab:std_leaderboard}).

First, \texttt{DocEnhance} estimates uneven illumination via morphological dilation ($\text{kernel}=31$) plus Gaussian smoothing ($\sigma=21$), divides RGB channels by the background field, applies $0.5\%$ percentile auto-contrast, and sharpens strokes via unsharp masking ($r=1.2, \text{percent}=130\%$). While rescuing $7$ shadowed items (\emph{Category~I}, \texttt{Prim.~I} in Table~\ref{tab:preproc_baselines}: $78.9\% \to 81.6\%$), it induces $11$ new failures ($\Delta_{\text{wild}}=-4.0\,\text{pp}$, $95\%$ bootstrap CI $[-12.0, +4.0]\,\text{pp}$, exact McNemar $p=0.48$) by boosting low-opacity pencil scratchwork into high-salience distractors and over-thresholding hairline diagram ticks (\emph{Category~II}, \texttt{Prim.~II}: $55.6\% \to 48.1\%$).

Second, \texttt{AutoOrient} queries {GPT-5.4} (\texttt{temperature=0}) to classify document orientation in $\{0^\circ, 90^\circ, 180^\circ, 270^\circ\}$ clockwise ($48\%, 36\%, 1\%, 15\%$ predicted across \textsc{HIW-100}, closely matching the $49\%$ human rotation rate) and applies lossless \texttt{PIL} transpose rectification. Although uprighting rotated captures lifts \emph{Category~I} ($84.2\%$) and \emph{Category~III} (\texttt{Prim.~III}: $80.4\%$, $+7$ rescues), diagonal student cursive and sideways margin drafts trigger $13$ orientation false-positives on upright or multi-panel problems ($\Delta_{\text{wild}}=-6.0\,\text{pp}$, $95\%$ CI $[-15.0, +3.0]\,\text{pp}$, $p=0.26$).

Third, cascading \texttt{AutoOrient + DocEnhance} compounds both error modes ($\Delta_{\text{wild}}=-7.0\,\text{pp}$, $61.0\%$ strict, $95\%$ CI $[-16.0, +1.0]\,\text{pp}$, $p=0.17$). Consistent with Table~\ref{tab:preproc_baselines} and Sec.~\ref{sec:recovery_matrix}, none of the three automatic preprocessing pipelines demonstrates a statistically significant aggregate benefit on \textsc{HIW-100} in this evaluation, motivating endogenous perceptual training rather than relying solely on external image filters.

\begin{table}[!t]
\centering
\caption{\textbf{Premise Oracle Recovery Ablation ($N=100$ Full and $N=54$ \texttt{SubStrict}) Across Five Cross-Tier MLLMs.} All three wild arms (\texttt{Raw Wild}, \texttt{+Stem}, \texttt{+Stem+Rel}) are evaluated under matched live checkpoints (\texttt{NoThink}, $T=0$; 2026-11-17 snapshot) paired with the original wild photograph, whereas \texttt{Clean} reports the frozen October \texttt{NoThink} reference (with \texttt{Qwen3.8-Flash-Next} using its cached \texttt{-FP8} clean run). $\Delta_{\text{Ora}}$ reports the paired \texttt{+Stem+Rel} minus \texttt{Raw Wild} gain (pp), paired $95\%$ bootstrap CI, rescues/regressions ($+r/-l$), exact two-sided McNemar $p$, and recovery of confirmed Clean-correct/Raw-Wild-incorrect drops (\texttt{Rec.}). Out of $1{,}500$ inference and $1{,}500$ judge calls ($99.9\%$ clean completion), two edge cases are graded fail-closed as incorrect: one local-endpoint timeout on \texttt{Qwen3.8-Flash-Next} \texttt{Raw Wild} (outside \texttt{SubStrict}; $45.5\%$ if excluded) and one upstream judge content-filter block on \texttt{GPT-5.4} \texttt{+Stem} (whose valid response repeated the non-optimal $4{,}500$ vs.\ $4{,}000$~RMB error graded incorrect in \texttt{Raw Wild} and \texttt{+Stem+Rel}).}
\label{tab:suppl_premise_oracle}
\resizebox{\linewidth}{!}{%
\setlength{\tabcolsep}{3.4pt}
\renewcommand{\arraystretch}{1.10}
\begin{tabular}{@{}l|cccccccc|ccccc@{}}
\toprule
\rowcolor{rossGroupTint}
 & \multicolumn{8}{c|}{\textbf{\color{abyss}Full \textsc{HIW-100} ($N=100$)}} & \multicolumn{5}{c}{\textbf{\color{abyss}Strictly Matched \texttt{SubStrict} ($N=54$)}} \\
\rowcolor{rossGroupTint}
\multirow{-2}{*}{\textbf{\color{abyss}Model}} & \textbf{\color{abyss}Clean} & \textbf{\color{abyss}Raw} & \textbf{\color{abyss}+Stem} & \textbf{\color{abyss}+Stem+Rel} & \textbf{\color{abyss}$\Delta_{\text{Ora}}$} & \textbf{\color{abyss}$95\%$ CI} & \textbf{\color{abyss}$+r/-l$} & \textbf{\color{abyss}$p$ / Rec.} & \textbf{\color{abyss}Raw} & \textbf{\color{abyss}+Stem} & \textbf{\color{abyss}+Stem+Rel} & \textbf{\color{abyss}$\Delta_{\text{Ora}}$} & \textbf{\color{abyss}$p$ / Rec.} \\
\midrule
\texttt{Kimi-k2.6}           & $93.0$ & $48.0$ & $57.0$ & $65.0$ & \gain{+17.0} & $[+9.0,+26.0]$  & $+19/-2$ & $2.21\times 10^{-4}$ / $40.4\%$ & $46.3$ & $57.4$ & $61.1$ & \gain{+14.8} & $2.15\times 10^{-2}$ / $33.3\%$ \\
\texttt{Qwen3.8-Max}         & $89.0$ & $59.0$ & $72.0$ & $68.0$ & \gain{+9.0}  & $[+1.0,+17.0]$  & $+14/-5$ & $6.36\times 10^{-2}$ / $36.4\%$ & $61.1$ & $75.9$ & $70.4$ & \gain{+9.3}  & $2.27\times 10^{-1}$ / $46.7\%$ \\
\texttt{Doubao-Seed-2.1-Pro} & $81.0$ & $49.0$ & $65.0$ & $65.0$ & \gain{+16.0} & $[+7.0,+25.0]$  & $+19/-3$ & $8.55\times 10^{-4}$ / $48.6\%$ & $46.3$ & $68.5$ & $68.5$ & \gain{+22.2} & $1.83\times 10^{-3}$ / $59.1\%$ \\
\texttt{Qwen3.8-Flash-Next}  & $77.0$ & $45.0$ & $59.0$ & $65.0$ & \gain{+20.0} & $[+10.0,+30.0]$ & $+24/-4$ & $1.80\times 10^{-4}$ / $50.0\%$ & $51.9$ & $64.8$ & $61.1$ & \gain{+9.2}  & $2.67\times 10^{-1}$ / $36.8\%$ \\
\texttt{GPT-5.4}             & $73.0$ & $15.0$ & $57.0$ & $61.0$ & \gain{+46.0} & $[+34.0,+58.0]$ & $+52/-6$ & $3.16\times 10^{-10}$ / $70.5\%$ & $13.0$ & $53.7$ & $51.9$ & \gain{+38.9} & $1.04\times 10^{-4}$ / $62.5\%$ \\
\midrule
\rowcolor{covercream}
\textbf{5-Model Mean}        & $82.6$ & $43.2$ & $62.0$ & $64.8$ & \gain{+21.6} & ---             & ---      & --- / $49.2\%$ ($51.4\%^{\dagger}$) & $43.7$ & $64.1$ & $62.6$ & \gain{+18.9} & --- / $47.7\%$ ($48.7\%^{\dagger}$) \\
\bottomrule
\end{tabular}}
\par\smallskip{\footnotesize $^{\dagger}$Pooled drop recovery across all confirmed Clean-correct/Raw-Wild-incorrect drops: $109/212$ on Full \textsc{HIW-100} and $56/115$ on \texttt{SubStrict}.}
\end{table}

\paragraph{Premise Oracle Recovery Ablation.}
To separate printed-text transcription limits from residual visual-spatial and attention-binding failures on unmodified wild photographs, Table~\ref{tab:suppl_premise_oracle} compares paired live snapshots across five cross-tier models under three controlled input arms: \texttt{Raw Wild} (image + instruction only), \texttt{+Stem} (+ human-verified printed transcription, excluding solutions), and \texttt{+Stem+Rel} (+ human-verified diagram/spatial mapping notes). On full \textsc{HIW-100}, injecting oracle printed text raises mean accuracy from $43.2\%$ to $62.0\%$ ($+18.8\,\text{pp}$), and adding diagram-relation notes reaches $64.8\%$ ($+21.6\,\text{pp}$), rescuing $109/212$ ($51.4\%$) of confirmed clean-only passes with highly significant paired gains for \texttt{GPT-5.4} ($15.0\% \to 61.0\%$, $+46.0\,\text{pp}$, $70.5\%$ drop recovery, $p=3.16\times 10^{-10}$), \texttt{Qwen3.8-Flash-Next} ($+20.0\,\text{pp}$), \texttt{Kimi-k2.6} ($+17.0\,\text{pp}$), and \texttt{Doubao-Seed-2.1-Pro} ($+16.0\,\text{pp}$). The effect persists cleanly on \texttt{SubStrict} ($N=54$: $43.7\% \to 64.1\% \to 62.6\%$, $+18.9\,\text{pp}$, rescuing $56/115=48.7\%$ of drops). At the same time, Table~\ref{tab:suppl_premise_oracle} reveals a striking upper-bound perceptual ceiling: even when given human-verified text \emph{and} diagram-relation descriptions alongside the photo, every model still plateaus at $61.0\text{--}68.0\%$ ($17.8\,\text{pp}$ below the $82.6\%$ Clean mean, leaving $48.6\%$ of wild drops unrecovered), and dense relation notes occasionally induce minor flips relative to \texttt{+Stem} alone (e.g., \texttt{Qwen3.8-Max} $72.0\% \to 68.0\%$, $+4/-8$). Unlike Table~\ref{tab:preproc_baselines}'s automatic image filters ($-4.0$ to $-7.0\,\text{pp}$, n.s.), oracle premise decoupling confirms that robust wild-photo solving requires overcoming both noisy premise extraction and non-textual cross-modal visual grounding errors.

\section{Per-Model Error Audit Breakdown ($N=288$)}
\label{sec:suppl_audit}

\begin{table}[!t]
\centering
\caption{\textbf{Per-Model Breakdown of All $N=288$ Audited Clean-Correct/Wild-Incorrect Responses Across 13 Models} (expanding Table~\ref{tab:taxonomy}, Sec.~\ref{sec:audit}). Error labels can co-occur, so row category counts can exceed the de-duplicated perceptual union (\textbf{Any Perc.}).}
\label{tab:suppl_per_model_audit}
\resizebox{\linewidth}{!}{%
\setlength{\tabcolsep}{4.6pt}
\renewcommand{\arraystretch}{1.10}
\begin{tabular}{@{}l|c|ccc|c|ccc@{}}
\toprule
\rowcolor{rossGroupTint}
\textbf{\color{abyss}Model} & \textbf{\color{abyss}Drops $N$} & \textbf{\color{abyss}I. Glyph} & \textbf{\color{abyss}II. Relations} & \textbf{\color{abyss}III. Separation} & \textbf{\color{abyss}Any Perc.\ (\%)} & \textbf{\color{abyss}Refusal} & \textbf{\color{abyss}Reasoning} & \textbf{\color{abyss}Budget} \\
\midrule
\texttt{Kimi-k2.6} & $21$ & $8$ & $10$ & $5$ & $20$ ($95.2\%$) & $0$ & $1$ & $1$ \\
\texttt{GPT-6-Astra} & $24$ & $10$ & $3$ & $5$ & $16$ ($66.7\%$) & $9$ & $1$ & $0$ \\
\texttt{Gemini-3.1-Pro} & $23$ & $7$ & $10$ & $7$ & $21$ ($91.3\%$) & $1$ & $0$ & $1$ \\
\texttt{Gemini-3.8-Flash}$^{\ddagger}$ & $12$ & $6$ & $5$ & $0$ & $11$ ($91.7\%$) & $1$ & $0$ & $0$ \\
\texttt{Kimi-K3} & $21$ & $7$ & $9$ & $4$ & $20$ ($95.2\%$) & $0$ & $1$ & $0$ \\
\texttt{Qwen3.8-Max} & $15$ & $7$ & $6$ & $4$ & $15$ ($100.0\%$) & $0$ & $0$ & $0$ \\
\texttt{Qwen3.5-397B-A17B} & $16$ & $6$ & $10$ & $1$ & $15$ ($93.8\%$) & $0$ & $1$ & $1$ \\
\texttt{Claude-Opus-5.5} & $14$ & $6$ & $5$ & $2$ & $13$ ($92.9\%$) & $1$ & $0$ & $0$ \\
\texttt{Doubao-Seed-2.1-Pro} & $12$ & $3$ & $4$ & $1$ & $8$ ($66.7\%$) & $5$ & $0$ & $0$ \\
\texttt{Qwen3.8-Flash-Next} & $22$ & $6$ & $9$ & $7$ & $20$ ($90.9\%$) & $1$ & $3$ & $1$ \\
\texttt{GPT-5.4} & $51$ & $12$ & $16$ & $29$ & $45$ ($88.2\%$) & $14$ & $1$ & $0$ \\
\texttt{DeepSeek-v4.1-flash} & $23$ & $9$ & $7$ & $3$ & $19$ ($82.6\%$) & $2$ & $0$ & $2$ \\
\texttt{Gemma-4-31B-IT} & $34$ & $14$ & $5$ & $13$ & $30$ ($88.2\%$) & $5$ & $2$ & $0$ \\
\midrule
\rowcolor{covercream}
\textbf{Total (Pooled, $N=288$)} & $288$ & $101$ ($35.1\%$) & $99$ ($34.4\%$) & $81$ ($28.1\%$) & \textbf{253 (87.8\%)} & $39$ ($13.5\%$) & $10$ ($3.5\%$) & $6$ ($2.1\%$) \\
\rowcolor{covercream}
\textbf{Per-Model Mean (13 Models)} & --- & --- & --- & --- & \textbf{88.0\% ($66.7\text{--}100.0\%$)} & --- & --- & --- \\
\bottomrule
\end{tabular}}
\par\smallskip{\footnotesize $^{\ddagger}$The frozen 13-model audit snapshot included \texttt{Gemini-3.8-Flash} alongside 12 models from Table~\ref{tab:std_leaderboard} ($291 \to 288$ after excluding $3$ source-cropping/constraint disputes on \texttt{\#089} and \texttt{\#060}; unexcluded perceptual rate $253/291=86.9\%$).}
\end{table}

Table~\ref{tab:suppl_per_model_audit} disaggregates the $N=288$ audited clean-correct/wild-incorrect drops by model. Three model-specific patterns stand out. First, the two models with the lowest perceptual union share---\texttt{GPT-6-Astra} and \texttt{Doubao-Seed-2.1-Pro} (both $66.7\%$)---do not suffer from reasoning failures ($1/24$ and $0/12$), but instead trigger frequent conservative legibility refusals ($9/24$ and $5/12$, respectively) on degraded photographs. Second, \texttt{GPT-5.4}'s steep wild collapse ($60.0\,\text{pp}$ gap in Table~\ref{tab:std_leaderboard}) is concentrated heavily in printed/handwritten separation failures ($29/51$ drops) and legibility refusals ($14/51$), explaining why supplying oracle printed stems in Table~\ref{tab:suppl_premise_oracle} lifts its accuracy by $+42.0\,\text{pp}$ ($15.0\% \to 57.0\%$). Third, mathematical reasoning errors remain rare across all $13$ audited models ($0\text{--}3$ cases per model), confirming that perceptual errors dominate wild drops model-wide rather than reflecting an outlier model.

\section{Extended Discussion of Limitations, Scope, and Ethical Considerations}
\label{sec:suppl_limitations}

\paragraph{Benchmark Scale and Domain Scope.}
\textsc{HIW-100} comprises $100$ curated Chinese homework problem groups skewed toward mathematics ($73\%$) and structured reading ($19\%$). While this focus exposes fine-grained symbol and diagram failures cleanly, it does not cover multilingual curricula, multi-page essays, or general natural-scene VQA.

\paragraph{Edition and Framing Confounds.}
Real-world student photographs exhibit $39\%$ edition differences and $5\%$ framing differences relative to digital question-bank originals (Sec.~\ref{sec:own_side_gold}). Own-Side Gold eliminates grading mismatches by evaluating each image strictly against its visibly printed premises, yet cannot guarantee identical reasoning difficulty on non-verbatim pairs. Our \texttt{SubStrict} ($N=54$), \texttt{SubEqAns} ($N=72$), and \texttt{Non-SubStrict} ($N=46$) stratifications (Table~\ref{tab:suppl_substrict} and Sec.~\ref{sec:suppl_stats}) verify that clean--wild gaps persist at comparable magnitude ($32.3\,\text{pp}$ vs.\ $35.7\,\text{pp}$ \texttt{NoThink}) when stems, sub-question counts, and reference answers match verbatim.

\paragraph{Blind Legibility Audit Scope.}
Our blind assessment (Sec.~\ref{sec:curation_funnel} and Sec.~\ref{sec:suppl_human}) confirms that STEM graduates can reliably recover the printed problem premises from every photograph ($\kappa=0.98$), rather than measuring human problem-solving accuracy.

\paragraph{Conditional Scope of Diagnostic Evidence.}
The $N=288$ error audit conditions on clean-pass/wild-fail responses rather than sampling unconditionally across all errors. Likewise, post-RoPE QKV probes on \texttt{Qwen3.5-397B-A17B} characterize layer-wise attention allocation rather than establishing internal causal circuitry, and the $2\times 2$ image intervention matrix covers $8$ selected evaluations where the blank-margin patch control yields a nonzero $2/8$ response (Table~\ref{tab:recovery_matrix}).

\paragraph{Compute Heterogeneity and Adaptation Generalization.}
Provider-specific reasoning budgets and hidden CoT interfaces vary across commercial endpoints, so the highest observed wild score ($69.0\%$ on \texttt{Qwen3.8-Max}) reflects tested configurations rather than a universal ceiling on test-time scaling. Both automatic preprocessing (Table~\ref{tab:preproc_baselines}) and ECPSA training (Table~\ref{tab:ecpsa}) are evaluated on a single model and single training run; assessing multi-seed variance, cross-architecture transfer, and interactive visual-search or zoom-in agents remains important future work.

\paragraph{Privacy and Ethical Release.}
All wild photographs are drawn from an educational query corpus permitting de-identified research use and were double-checked by two annotators to strip all personally identifiable information prior to freezing \textsc{HIW-100}. Synthetic ECPSA training views are constructed exclusively from the public BSD-3-Clause \textsc{CMM-Math} dataset~\cite{liu2024cmmmath} with verified zero item overlap.

\section{Extended Six-Case Failure Atlas and Full 4-Panel Attention Probe}
\label{sec:suppl_qualitative}

Figures~\ref{fig:suppl_qual6} and~\ref{fig:suppl_qkv4} provide the extended six-case qualitative failure atlas across the three perceptual error categories (adding companion cases \texttt{\#050} ruler reading, \texttt{\#013} 3D cuboid water tanks, and \texttt{\#093} vector projection alongside \texttt{\#007}, \texttt{\#041}, and \texttt{\#086} from Fig.~\ref{fig:qualitative}) and the full four-panel \texttt{Qwen3.5-397B-A17B} post-RoPE QKV probe (adding companion trapezoid case \texttt{\#034} and the targeted $2\times 2$ image intervention matrix matching Table~\ref{tab:recovery_matrix}).

\clearpage
\begin{suppFigure}
  \includegraphics[width=0.98\linewidth]{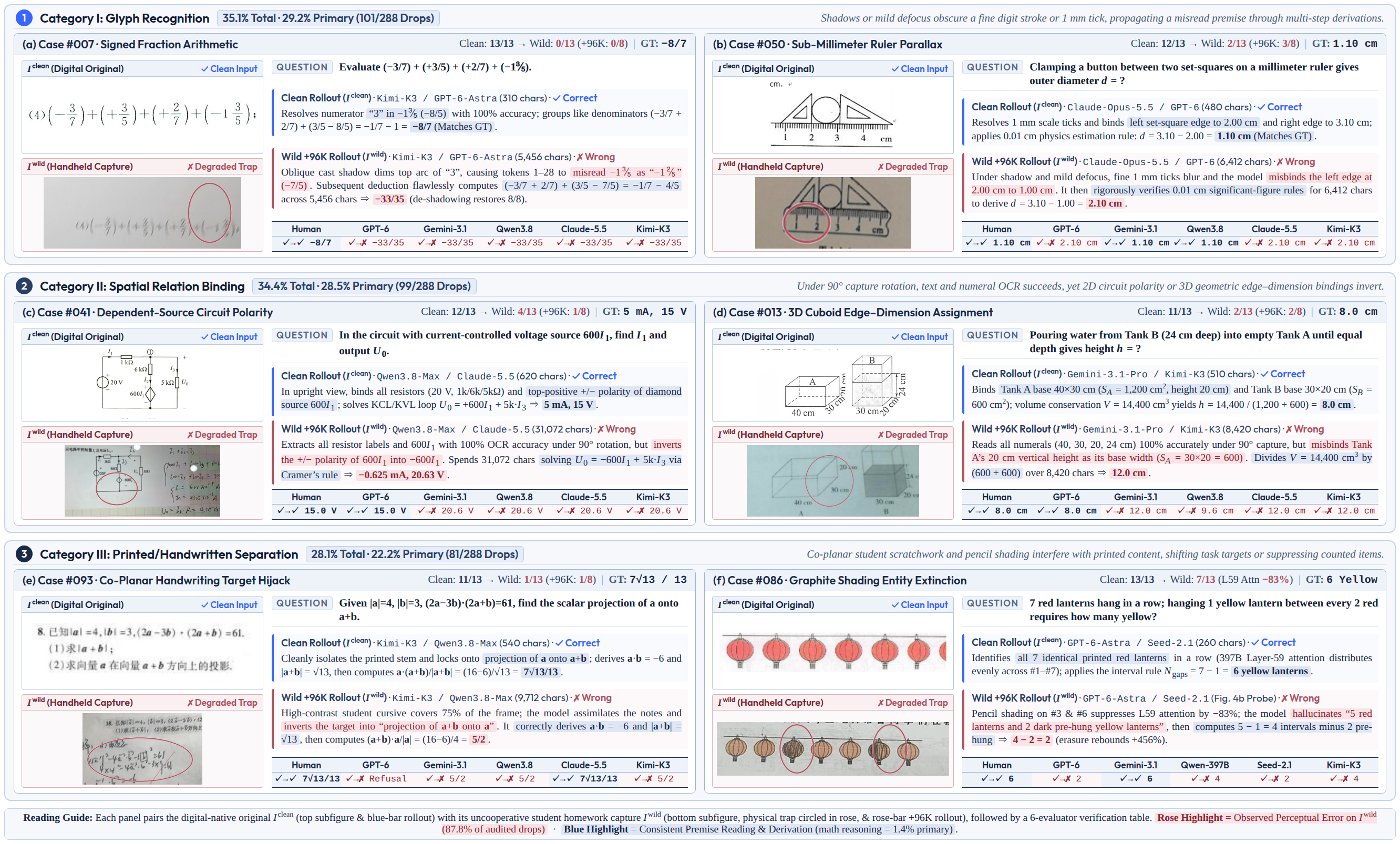}
  \captionsetup{skip=5pt}
  \caption{\textbf{Extended Six-Case Failure Atlas Across the Three Perceptual Categories}, pairing $I^{\text{clean}}$ and $I^{\text{wild}}$ across Category~I (glyph recognition; \textbf{a}: \texttt{\#007}, \textbf{b}: \texttt{\#050}), Category~II (spatial relation binding; \textbf{c}: \texttt{\#041}, \textbf{d}: \texttt{\#013}), and Category~III (printed/handwritten separation; \textbf{e}: \texttt{\#093}, \textbf{f}: \texttt{\#086}).}
  \label{fig:suppl_qual6}
\end{suppFigure}

\vspace{8pt}
\begin{suppFigure}
  \includegraphics[width=0.98\linewidth]{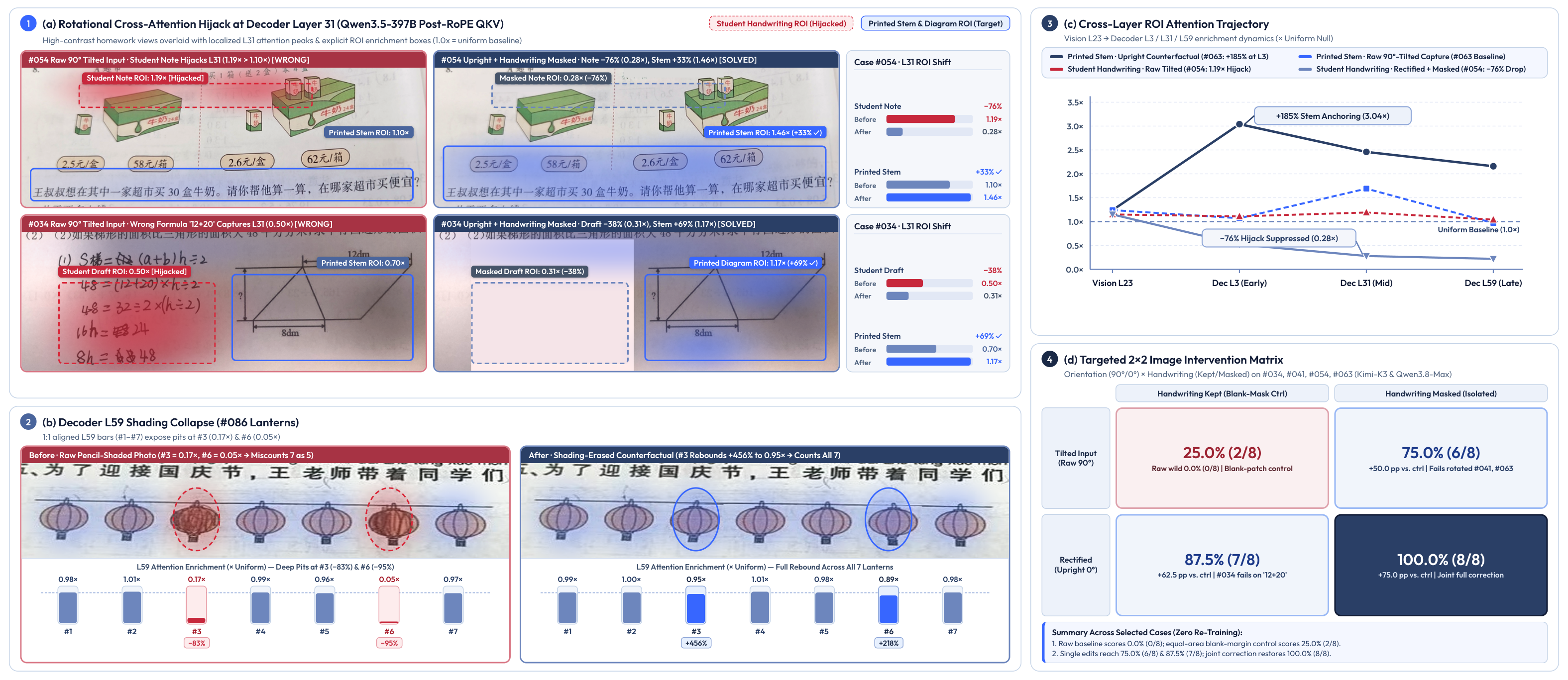}
  \captionsetup{skip=5pt}
  \caption{\textbf{Four-Panel Post-RoPE QKV Attention Probe and Targeted $2\times 2$ Intervention Matrix on {Qwen3.5-397B-A17B}}, showing \textbf{(a)} Decoder L31 attention shifts under orientation correction and handwriting removal (\texttt{\#054} and companion trapezoid \texttt{\#034}), \textbf{(b)} Decoder L59 attention responses on pencil-shaded lanterns (\texttt{\#086}), \textbf{(c)} cross-layer ROI enrichment trajectory, and \textbf{(d)} targeted $2\times 2$ image interventions matching Table~\ref{tab:recovery_matrix} (raw baseline $0.0\%$, $0/8$; equal-area blank-margin patch control $25.0\%$, $2/8$).}
  \label{fig:suppl_qkv4}
\end{suppFigure}

\ifdefined\ispevekreport
\stopcontents[appendix]
\fi

\end{document}